%% file: main.tex
\documentclass{article} 
\usepackage{iclr2027_conference,times}

\input{math_commands.tex}

\usepackage{hyperref}
\usepackage{url}
\usepackage{graphicx}
\graphicspath{{./}{iclr2027/}}
\usepackage{subcaption}
\usepackage{placeins}

\title{When and How to Apply Visual Instructions for Vision-Language-Action Models}

\author{Aleksander Wojsz\textsuperscript{1,2,}\thanks{Equal contribution.}\hspace{0.4em}, Franciszek Sobota\textsuperscript{1,2,}\footnotemark[1]\hspace{0.4em}, Marek Cygan\textsuperscript{1,2}, \\ \textbf{Markus Wulfmeier\textsuperscript{1,3} \& Mateusz Wyszy\'nski\textsuperscript{1,2}} \\
\textsuperscript{1}Nomagic \quad \textsuperscript{2}University of Warsaw  \quad \textsuperscript{3}Mila - Quebec AI Institute
}

\iclrfinalcopy 
\begin{document}

\maketitle
\lhead{Preprint.}

\begin{abstract}
Vision-Language-Action (VLA) models require precise task instructions to reliably control robots. Visual instructions can reduce the ambiguity of language inputs and improve steerability by marking targets directly in camera images, but their effectiveness depends on when and how targets are marked. We systematically ablate instruction timing, shape, delivery format, and view coverage in simulation, using existing policy image inputs without architectural changes. Live markers updated at every observation substantially outperform static, first-frame markers. Short delays have little effect, enabling computationally complex live annotations, whereas delays of several seconds make policies trained with live markers perform worse than policies trained and evaluated with static markers. Across policy backbones and tasks, marker shape interacts with policy and task characteristics, with masks and bounding boxes providing reliable overlay choices. We further compare overlays, blur, blackout, and separate-image instructions, as well as which camera views carry them. On three real-robot tasks, visual instructions consistently improve performance over language alone. These results establish the practical benefits of visual steering and identify temporal alignment and visual design as key factors in reliable robot control.

\end{abstract}

\section{Introduction}

\begin{figure}[t]
\centering
\includegraphics[width=\linewidth]{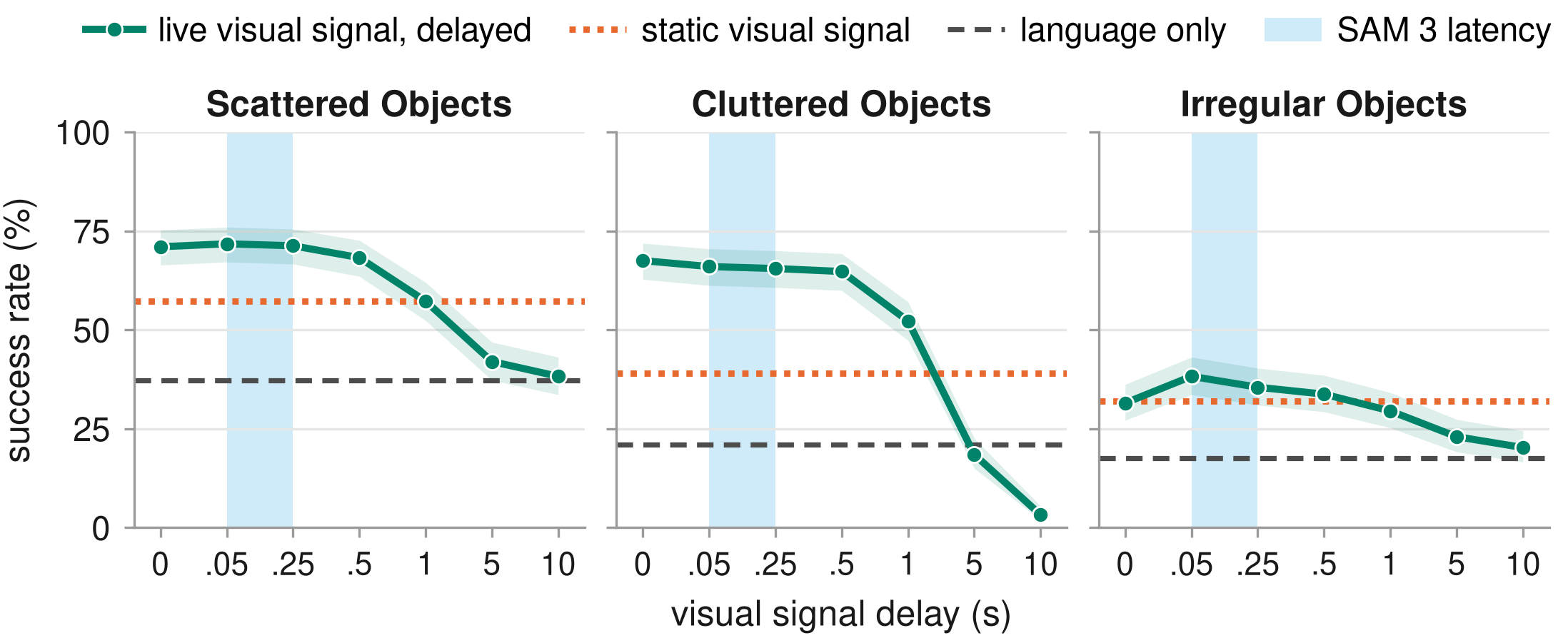}
\caption{Timing of the visual signal. Success rate of $\pi_{0.5}$ with 95\% Wilson confidence intervals in three simulated environments when the policy trained with the live signal receives a signal delayed by up to 10~s (non-uniform scale). A delay of zero is the live signal, updated at every observation. The dotted line is a policy trained and evaluated with a static signal, computed once on the first observation, and the dashed line is the language-only baseline. The blue region marks the latency of SAM~3 when it generates masks for three cameras. The live signal outperforms the static one in two of the three environments, and short delays have little effect.}
\label{fig:figure-1}
\end{figure}

Vision-Language-Action (VLA) models have emerged as a promising path towards generalist robot policies: a single network that maps camera observations and instructions to complex motor behaviour~\citep{brohan2023rt2, kim2024openvla, black2024pi0, intelligence2025pi05, geminirobotics2025}. Their usefulness, however, depends on accurately specifying what a robot should do. Recent evaluations show that VLAs frequently ignore or shortcut the instruction when the scene alone hints at a familiar task~\citep{liberoplus2025, liberocf2026}, that fine-tuning on a narrow task distribution further reduces responsiveness to novel instructions~\citep{breakinglockin2026}, and that switching instructions mid-rollout is unreliable even for current models~\citep{resteer2026}. Language is also inherently ambiguous when several objects could match a description, and even a precise description gives no guarantee that the policy resolves the reference correctly.

Visual guidance can make task-relevant objects and locations explicit to a robot policy. Since VLAs already consume multiple image streams, we can supply visual signals through the policy's existing inputs without architectural modification. Prior work has conditioned manipulation policies on visual markers of the target~\citep{stone2023moo, huang2025robogroundroboticmanipulationgrounded, yu2026maskwamunifyingmaskprompting, liang2026pixelvla, li2025controlvla, wang2026vpvla}, but in each case the marker is bundled with a dedicated architecture. Often it is supplied only once, on the first observation~\citep{yu2026maskwamunifyingmaskprompting, huang2025robogroundroboticmanipulationgrounded, liang2026pixelvla, stone2023moo}, but sometimes it is updated throughout the episode~\citep{li2025controlvla}. To our knowledge, the two have never been compared, and it is unknown how sensitive a policy is to a delayed signal. We therefore treat the timing of the visual instruction as one of the main variables of our study, and compare a live signal, signals delayed by up to 10~s, and a static signal, all supplied to a pretrained policy without modifying its architecture. We complement the timing analysis with a controlled grid over signal shape, delivery format, and view coverage.

Our contributions are:

\begin{itemize}
    \item We show that keeping the signal temporally aligned with the observation is the crucial factor. As Figure~\ref{fig:figure-1} illustrates, a signal updated at every observation, rather than fixed from the first one, is a substantial and largely free source of improvement, beyond the choice of signal shape and delivery format. A delay of up to 0.5~s has little effect on the success rate (Figure~\ref{fig:figure-1}), so the signal can be computed asynchronously without introducing latency. When the signal is delayed by 5~s or more, the policy trained with a live signal falls below the policy trained and evaluated with a static signal, for both $\pi_{0.5}$ and GR00T.
    \item We systematically compare signal delivery across three shapes, four delivery formats, and view coverage, choices that prior work ablates one at a time, with mixed conclusions. The best shape depends on the backbone and task, but masks and bounding boxes work well for all evaluated policies.
    \item We supply the signal through the policy's existing image inputs, with no architectural changes, which makes it simple to add to a pretrained VLA. In simulation, it improves over a language-only baseline trained on the same demonstrations for four backbones.
    \item We evaluate visual instructions on real robots on three tasks under a blinded, randomised-block protocol. Visual instructions improve success over language alone in every case.
\end{itemize}

\section{Related Work}
\label{related_work}

\paragraph{Additive visual guidance for manipulation policies.}
Several works condition a policy on a visual marker of the target. MOO~\citep{stone2023moo} appends a single-pixel marker from an open-vocabulary detector to the observation of an RT-1 policy; RoboGround~\citep{huang2025robogroundroboticmanipulationgrounded} feeds target and placement masks from a fine-tuned GLaMM into a GR-1 reproduction trained from scratch, through channel concatenation and a mask-guided perceiver; MaskWAM~\citep{yu2026maskwamunifyingmaskprompting} anchors a world-action model on a first-frame SAM~3 mask and trains it to propagate that mask forward; PixelVLA~\citep{liang2026pixelvla} adds a prompt encoder, a multiscale pixel-aware encoder, and a new action decoder to the base VLA, trained in two stages on a 160K-episode auto-annotated dataset. In each case, the signal comes with its own integration mechanism, so its properties are never varied independently of the architecture. We keep the policy architecture unmodified, supply the signal through its existing image inputs, treat format and quality as the experimental variables, and check that the conclusions carry over to real hardware.

\paragraph{Timing of the visual signal.}
Prior work fixes the timing of the signal as part of the method. MOO, RoboGround, MaskWAM, and Point-VLA~\citep{yu2025point} compute the signal once, from the first observation. \citet{li2025controlvla} track the target throughout the episode, VP-VLA~\citep{wang2026vpvla} recomputes the prompt when the gripper state changes, and PEEK~\citep{zhang2025peek} queries a VLM at a fixed interval, with each query taking several seconds. \citet{wu2026choose} draw a bounding box at every step and also give the policy the first frame with its box, which helps when the detector misses the target, and \citet{wu2025sam2grasp} show that a policy conditioned on a box drawn in every frame degrades sharply when input frames are dropped. None of these works compares a live signal with a static one, or measures how sensitive a policy is to signal delay.

\paragraph{Comparisons of signal shape and format.}
Several works ablate one of these choices in their own setup, with mixed conclusions. For a frozen VLA, \citet{lee2025bring} find that a mask works far better than a box or a point, and \citet{tsai2026direct} report that a point marker drawn on the image helps much less than a point injected into the action head. Point-VLA finds a drawn box better than an image in which everything outside the box is blacked out. PEEK blacks out the task-irrelevant regions of the image and improves the policies in its authors' experiments, but \citet{wu2026topology} find that it makes the policy worse than without any visual prompt on two of their three tasks. We cross shape, format, and view coverage in a single setup, and repeat the comparison across backbones.

\paragraph{Subtractive interventions.}
BYOVLA~\citep{hancock2024runtimeobservationinterventionsmake} and OBEYED-VLA~\citep{vo2026clutterrobustvisionlanguageactionmodelsobjectcentric} also improve VLAs without architectural modification, but by removing content: BYOVLA inpaints task-irrelevant regions at test time, and OBEYED-VLA fine-tunes on observations in which everything outside VLM-selected regions is blanked and the remainder replaced by estimated depth. Both re-segment the selected regions at every step, and both ablate components of their own pipeline (the sensitivity probe and per-step re-probing in BYOVLA; cross-view matching and depth in OBEYED-VLA), but neither varies the signal itself: the intervention is always removal, the view coverage is fixed, and freshness is never treated as a factor. Removal also leaves the policy with no intact RGB to fall back on; OBEYED-VLA's own failure analysis reports that when occlusion breaks base-view selection, the policy has no recourse even when the wrist view is clean. An additive signal alongside intact RGB avoids this dependency: the policy always retains the full observation, so a segmentation error weakens the hint without corrupting what the policy sees. Our sweep spans both families: blackout and blur are the subtractive end of our delivery axis, overlay is the additive end. We also vary view coverage and temporal freshness.

\paragraph{Other visual instruction channels.}
Visual instructions can carry content other than a target reference. RT-Trajectory~\citep{gu2023rttrajectory} and MolmoAct~\citep{lee2025molmoact} condition on a sketched or predicted end-effector path; goal-image conditioning~\citep{myers2023grif,octo2024} specifies a desired end state; Interleave-VLA~\citep{fan2025interleavevla} places a reference image of the target inside the language instruction rather than in the observation. These channels specify \emph{what} to achieve or \emph{how} to move, and are complementary to the per-observation reference signal we study. Set-of-Mark prompting~\citep{yang2023setofmark}, MOKA~\citep{fang2024moka}, and CrayonRobo~\citep{li2025crayonrobo} overlay marks on images to elicit grounding from a VLM planner, whose output is then executed by a separate controller; our signal is consumed directly by the low-level policy at every step.

\section{Methodology}
\label{methodology}

\begin{figure}[h]
\centering
\includegraphics[width=\linewidth]{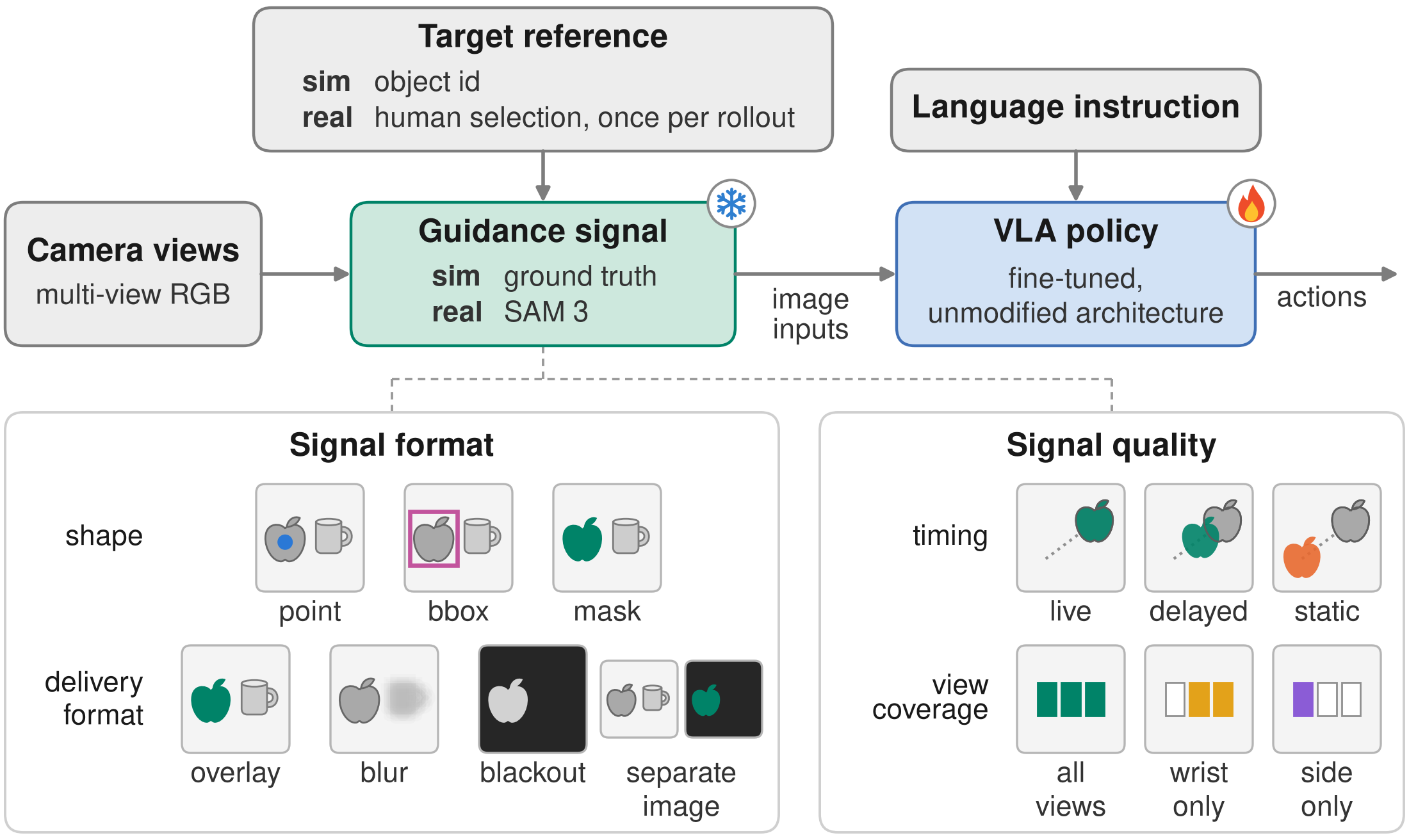}
\caption{Overview of our study. A visual instruction is produced from the camera views as a guidance signal and passed to the policy through its existing image inputs. The policy architecture is unmodified. In simulation, we control both the format (e.g., point, bbox, mask) of the signal and its quality (e.g., delay). In the icons, the apple is the target and the mug is another object in the scene. We find that the signal quality often matters most. We then validate the resulting configuration on real robots.}
\label{fig:method}
\end{figure}

Figure~\ref{fig:method} shows the overview of our work. Given camera observations, a guidance signal marking the target is produced, then composited onto the RGB input. The resulting conditioned image is passed to a pretrained VLA policy through its existing image inputs, exactly as an unconditioned RGB frame would be, with no architectural modification, auxiliary loss, or dedicated fusion module. The policy is fine-tuned end-to-end on demonstrations augmented with this signal. Unless stated otherwise, each condition we compare is a separately fine-tuned policy: the signal is applied identically during training and evaluation.

We organise our study in two stages. We first run an extensive investigation in simulation, where mask quality, coverage, and timing can be controlled precisely, and where the cost of an evaluation allows a sweep over the design space. The bulk of our experiments use $\pi_{0.5}$~\citep{intelligence2025pi05} as the base policy. To check that our findings are not an artefact of this one backbone, we additionally run a smaller, targeted comparison across $\pi_0$~\citep{black2024pi0}, GR00T~N1.7~\citep{nvidia2025groot, nvidia2026groot17}, and SmolVLA~\citep{shukor2025smolvla}. Finally, we take the most important findings to real hardware and design a careful evaluation protocol that preserves as much of the paired structure of simulated evaluation as physical constraints allow.

\subsection{Visual Signal Design Space}
Prior work has shown that some form of visual guidance can improve manipulation policies. In many works, however, the visual signal was delivered in a simplified way (e.g., static view from the first rollout observation), relying on the architecture to cope with that. We treat the guidance signal itself as a design space and systematically study the importance of this design space. We consider two categories of features: format and quality.

\subsubsection{Visual Signal Format}

The guidance signal can take various shapes, and each shape can be translated into a visual instruction in various ways. We consider three shapes: a point, a bounding box, and a segmentation mask. We then analyse each shape in terms of the delivery format (skipping obviously bad ones, e.g., point blackout):

\begin{itemize}
    \item overlaying the signal on the RGB inputs at opacity $\alpha = 0.75$;
    \item supplying the signal as a separate image alongside the camera views;
    \item blacking out the background;
    \item blurring the background;
\end{itemize}
Appendix~\ref{app:rendering} shows the resulting policy inputs. During format experiments, we assume the guidance signal is available in each camera view and is temporally and spatially consistent with the ground truth (available in simulation).

\subsubsection{Visual Signal Quality}
\label{section:signal-quality-methodology}

For a given format, signal quality can affect performance. We therefore analyse this aspect, holding format and shape fixed at mask overlay and varying two dimensions: signal delay and view coverage.

\begin{figure}[h]
\centering
\includegraphics[width=\linewidth]{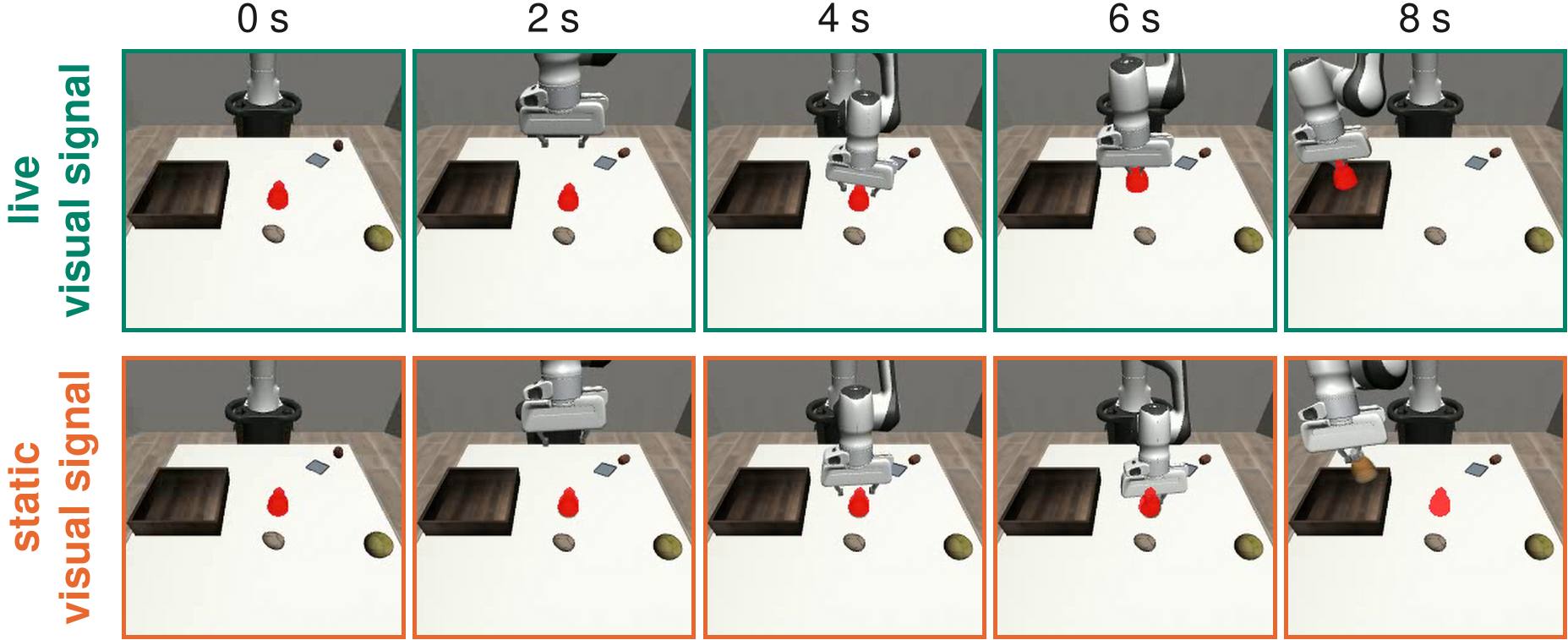}
\caption{What the policy sees under the two extremes of the signal-delay axis. Top: a live signal, recomputed at every observation. Bottom: a static signal, computed once from the first observation and held fixed while the scene changes. The delayed condition lies between the two.}
\label{fig:static-live-example}
\end{figure}

\paragraph{Signal delay.} The visual signal can be recomputed at every observation to track the target as the scene changes, or computed once and held fixed (the static case used by prior work). We sweep this axis between these two extremes (Figure~\ref{fig:static-live-example}): a live signal (recomputed at every observation), signals generated from an observation up to 10 s in the past, and a static signal (computed once from the first observation and never updated). 

The delayed signals matter in practice. Generating a fresh mask takes time: SAM~3~\citep{carion2025sam3}, for example, needs about 75 ms per image on an RTX 5090 GPU, and a policy can observe several camera views at every step. A moderate delay can be absorbed by computing the signal ahead of time, without adding inference-time latency. We test whether such a delay still captures most of the benefit of a live signal, or whether performance degrades as delay grows.

\paragraph{View coverage.} We compare providing the mask in every camera view against providing it only in a subset of views, the two wrist cameras or the side camera (with the remaining views left as plain RGB, Figure~\ref{fig:inputs-coverage}), to test whether the signal is needed in every view or whether some views are enough.

\section{Experiments and Results}

\subsection{Environments}

\begin{figure}[h]
\centering
\includegraphics[width=0.8\linewidth]{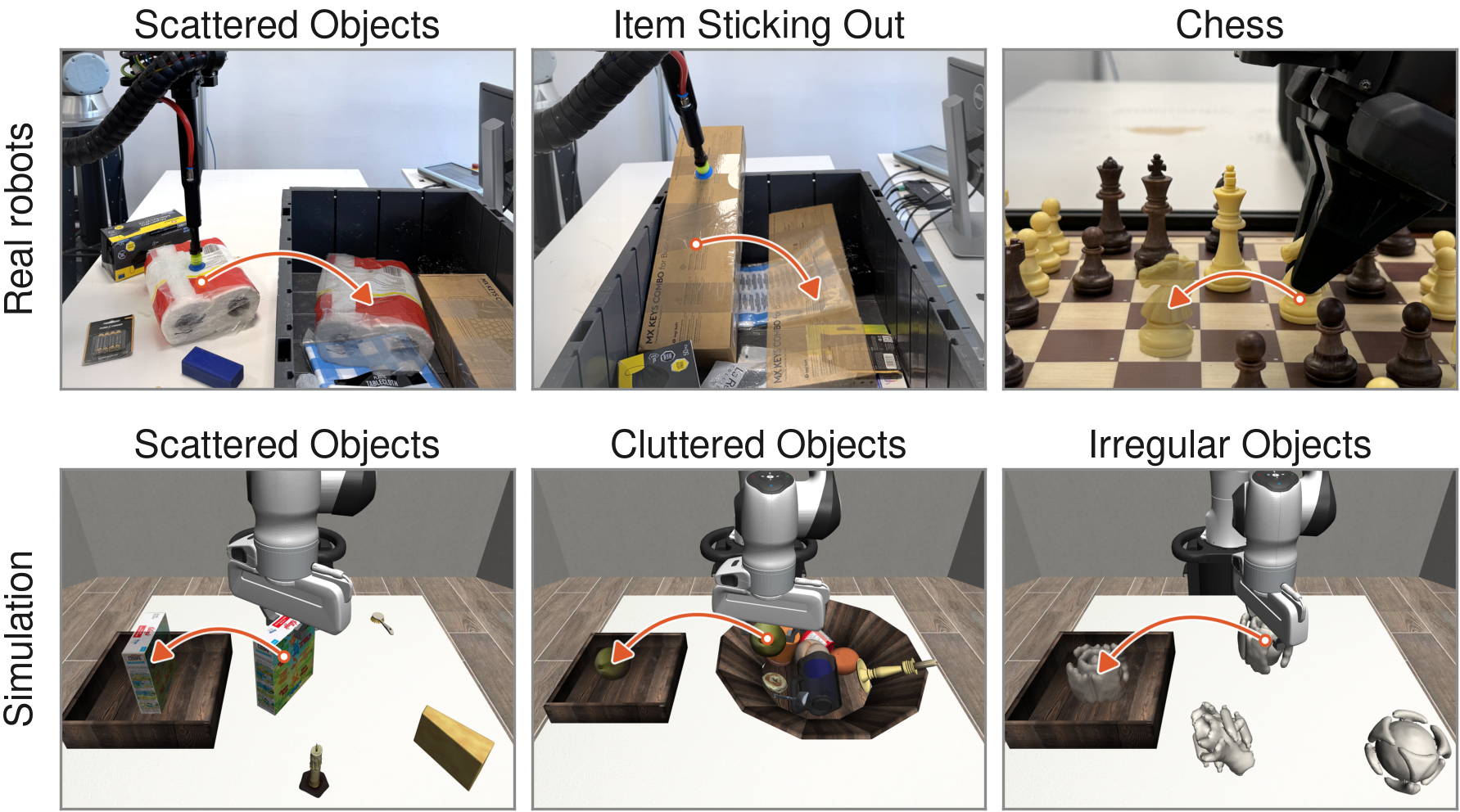}
\caption{Environments. Top: the three real-world environments, Scattered Objects, Item Sticking Out, and Chess. Bottom: the three simulated environments, Scattered Objects, Cluttered Objects, and Irregular Objects. In all environments except Chess, test objects were unseen during training.}
\label{fig:envs}
\end{figure}

We implement three simulation and three real-world environments. Figure~\ref{fig:envs} presents the example images of each environment. Except for Chess, the target is always an object unseen during training.

\paragraph{Simulation.} 

All three are pick-and-place tasks in which the goal is to place a target object in a dedicated bin, but they differ in how hard the target is to single out and grasp.

\begin{itemize}
    \item Scattered Objects. Five items placed without clutter, i.e., far enough apart that the target can be grasped without interacting with other objects.
    \item Cluttered Objects. The same goal, but a random pile of objects is created in a bowl. The target is always somewhere on top of the pile; we enforce this by dropping the target last, at a random position, once the rest of the pile is in place.
    \item Irregular Objects. The same goal, but the items are procedurally generated shapes that are hard to grasp and require long textual descriptions to identify.
\end{itemize}

\paragraph{Real world.}
\label{section:real-world-envs}

\begin{itemize}
    \item Scattered Objects. At least 5 items placed on a tabletop, with the goal of placing the target in a dedicated bin. This is the counterpart of the simulated task with the same name.
    \item Item Sticking Out (ISO). Items are placed in a bin such that one protrudes above its rim, and the goal is to place that item fully inside. The task is inspired by production deployments, where such edge cases can block a system until resolved. It also serves as a control for the visual signal: by construction, exactly one item protrudes, so the target can be identified from the scene alone, and the instruction carries no referential ambiguity. Any benefit from visual guidance here must come from the subset of instances where the target is hard to perceive, for example when it is not visible in the wrist cameras at the start of the episode, rather than from resolving which object is meant.
    \item Chess. The goal is to move a chess piece from a source square to a target square. The instruction therefore specifies two locations. Accordingly, the visual instruction marks both the source and the target square, in different colours. In this task, we additionally evaluate visual instructions provided without any textual instruction, to test whether the visual and language signals are complementary.
\end{itemize}

More information on the hardware setup used for each of the real-world tasks can be found in Appendix~\ref{app:rrc}.

\subsection{Results}

In simulation, unless stated otherwise, every result is a $\pi_{0.5}$ policy after 60k training steps, evaluated on 400 episodes; error bars and shaded regions are 95\% Wilson intervals. Table~\ref{tab:envs} in Appendix~\ref{app:setup} lists the data and evaluation budget of every environment, including the real robots. We start with the signal format and then turn to the signal quality.

\subsubsection{Visual Signal Format}
\label{section:format-results}

\begin{figure}[t]
\centering
\includegraphics[width=0.9\linewidth]{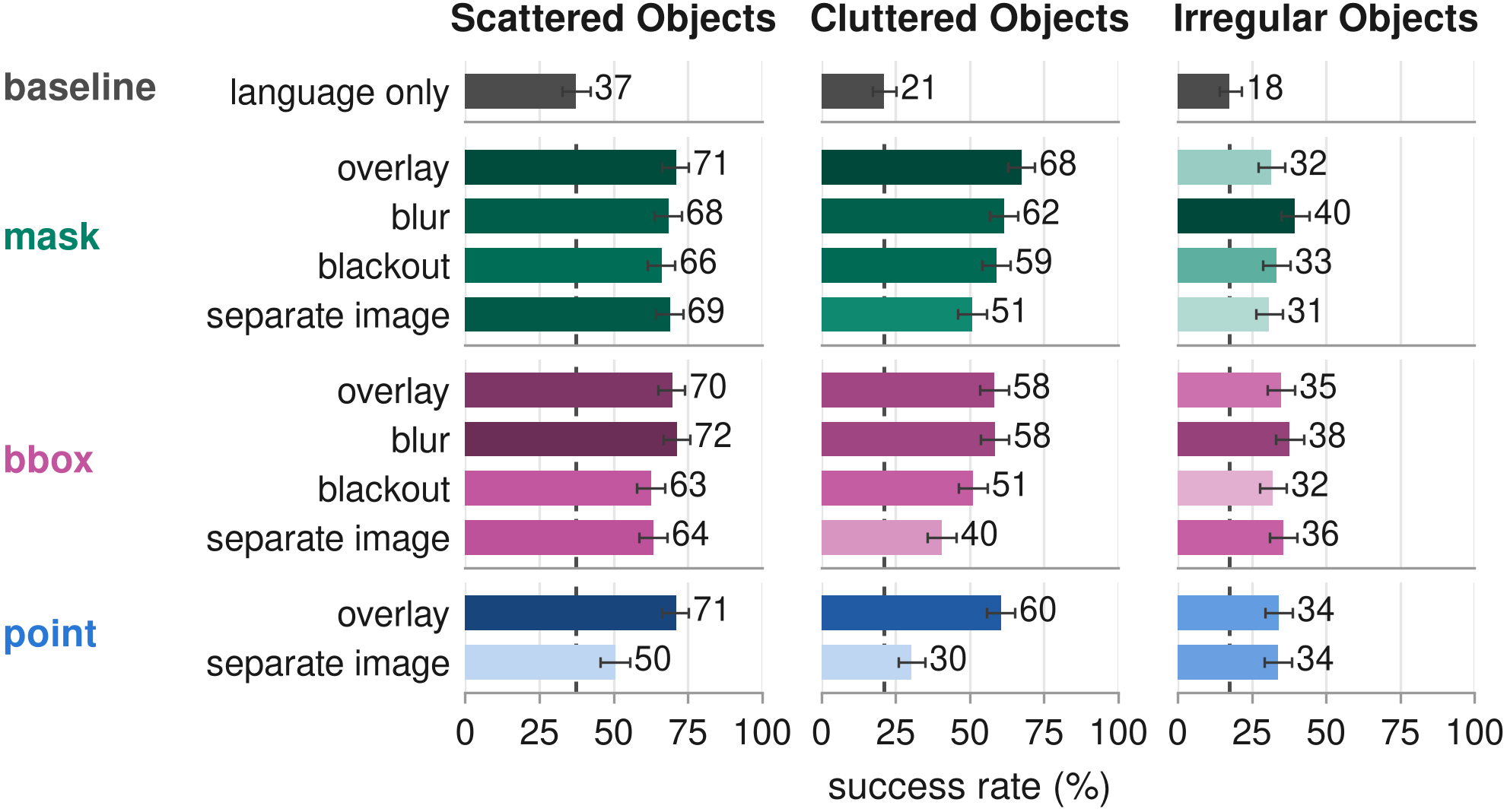}
\caption{Signal format sweep. Success rate of $\pi_{0.5}$ for signal shape and delivery format in each simulated environment. The language-only baseline is shown at the top and marked by the dashed line.}
\label{fig:signal-format}
\end{figure}

\begin{figure}[!b]
\centering
\includegraphics[width=0.7\linewidth]{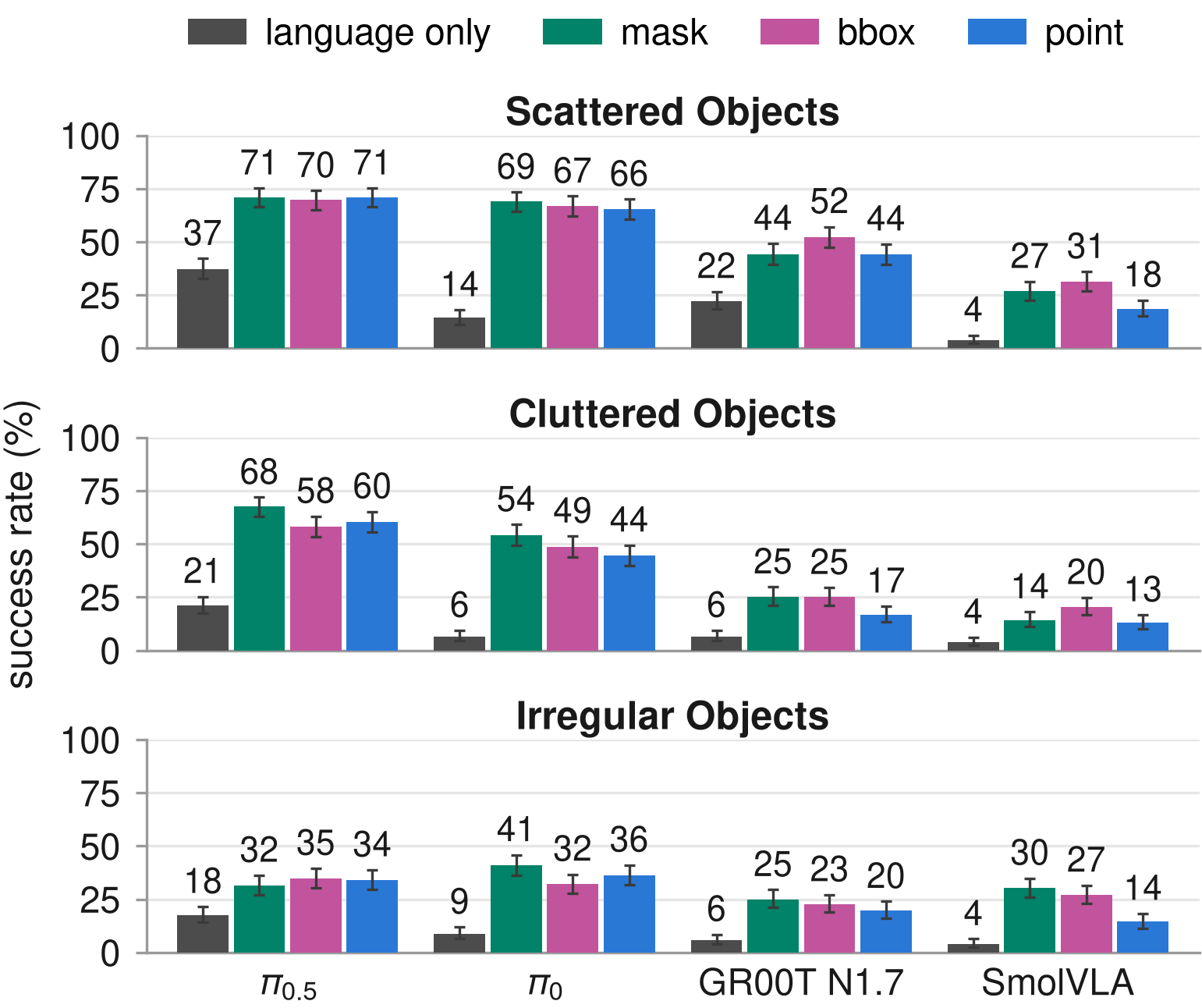}
\caption{Visual guidance across policies. Success rate across visual signal shapes in each simulated environment for four VLA backbones. The format is held fixed at overlay.}
\label{fig:other-policies}
\end{figure}

Figure~\ref{fig:signal-format} presents the success rate for each combination of signal shape (point, bounding box, mask) and delivery format (overlay, blur, blackout, separate image). In Scattered Objects, shape matters little, as point, bounding box, and mask perform comparably. In Cluttered Objects, the mask is the best shape in every format. Format matters more, as formats that preserve the policy's pretrained visual distribution (overlaying, blur) tend to outperform formats that alter that distribution more drastically (blackout, separate image). In Irregular Objects, where grasping is important, blur tends to outperform other formats. Nevertheless, all conditions substantially outperform the unconditioned baseline, confirming that visual guidance helps a pretrained VLA. Based on this sweep, due to computational reasons, we standardise on mask overlay for the signal quality and real-robot experiments.

Figure~\ref{fig:other-policies} repeats the shape comparison for three further backbones, $\pi_0$, GR00T, and SmolVLA, with the delivery format fixed to overlay. Visual guidance improves over the language-only baseline for every policy in every environment, in most cases by a wide margin, so the effect is not specific to $\pi_{0.5}$. The shape comparison, however, is not uniform across policies. For GR00T and SmolVLA, a point is consistently the weakest signal and a mask or box the strongest.

\citet{lee2025bring} find that, for a frozen VLA, a mask works far better than a box or a point. For our fine-tuned policies, the three shapes are much closer for all four backbones (Figure~\ref{fig:other-policies}). Point-VLA~\citep{yu2025point} finds that masking out the background is worse than drawing the box on the full image. We see the same for $\pi_{0.5}$: blackout is worse than overlay on Scattered and Cluttered Objects (Figure~\ref{fig:signal-format}). We compare with prior work in more detail in Appendix~\ref{app:prior-work}.

\subsubsection{Visual Signal Quality}

Section~\ref{section:signal-quality-methodology} posed two questions about signal quality: whether it must be temporally up to date, and whether guidance must be available in every camera view. Both experiments use the mask overlay format (Section~\ref{section:format-results}).

\paragraph{Signal delay.} Prior work often used static conditioning from a single observation. Figure~\ref{fig:figure-1} shows how delay of the visual signal impacts performance. The static condition is a separately trained policy, consistent with the rule we use throughout the paper. The delayed conditions are not: they evaluate the policy trained with a live signal while feeding it a signal computed from an earlier observation. This measures how much staleness a live-trained policy tolerates at inference, which is the practically relevant question.

\begin{table}[h]
\centering
\caption{Success rate (\%) of the live-trained $\pi_{0.5}$ policy at short signal delays, and of the static policy. SAM~3 segments an image in about 75~ms on an RTX~5090, so a mask computed asynchronously for all three cameras lags the image by roughly 0.1-0.25~s, where success stays close to that of the live signal.}
\label{tab:sam-latency}
\small
\begin{tabular}{lccc}
\hline
Signal delay & Scattered Objects & Cluttered Objects & Irregular Objects \\
\hline
0~s (live) & 71 & 68 & 32 \\
0.05~s & 72 & 66 & 38 \\
0.25~s & 71 & 66 & 36 \\
0.5~s & 68 & 65 & 34 \\
\hline
static ($\infty$) & 57 & 39 & 32 \\
\hline
\end{tabular}
\end{table}

We see that a static signal causes a drop in performance: from 71\% to 57\% on Scattered Objects and from 68\% to 39\% on Cluttered Objects, while on Irregular Objects the two signals perform alike. Providing the static signal only in the side view does not change this (Appendix~\ref{app:static-side}).
Reasonably delayed masks, however, recover nearly all of the live condition's performance, degrading only as the delay grows large. Since a moderate delay can be absorbed by computing the mask ahead of the observation, the benefit of an up-to-date signal is available without adding inference-time latency. The runtime of SAM~3 falls within this range (Table~\ref{tab:sam-latency}). At delays of 5~s and more, the live-trained policy falls below the static policy, even though a static signal is the limit of infinite delay. On Cluttered Objects, it falls even below the language-only baseline. We attribute this to the training–evaluation mismatch noted above: the static policy was trained on a stale signal and has learned to treat it as a coarse hint, whereas the live-trained policy was never exposed to staleness and is misled when the signal disagrees with the scene. The episode lengths are consistent with this (Appendix~\ref{app:delay-length}): the policy trained with a live signal takes longer to complete the task when its signal is delayed, while the static policy does not slow down in this way. The comparison that matters in practice is at short delays, where the live-trained policy loses little success and barely any speed, and clearly outperforms the static one.

The same pattern holds for GR00T (Appendix~\ref{app:groot}): the live signal is better than the static one by 5 to 9 percentage points, success degrades as the delay grows, and at delays of 5~s and more the live-trained policy falls below the static policy in all three environments.

\begin{figure}[h]
\centering
\includegraphics[width=0.9\linewidth]{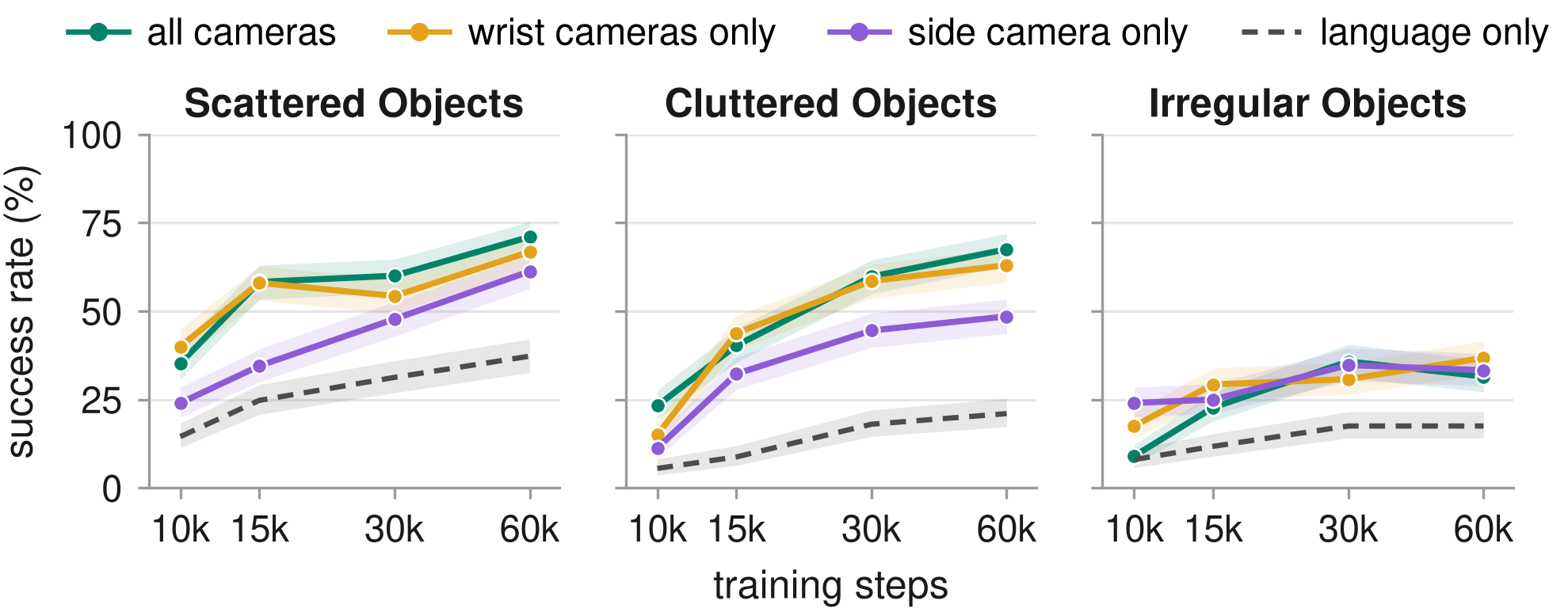}
\caption{View coverage. Success rate of $\pi_{0.5}$ in the three simulated environments when the visual instruction is provided in every camera view versus in selected views, with the remaining views left as plain RGB. Format and delay are held fixed at mask overlay and the live signal. Each curve is one training run, evaluated at four checkpoints. Shaded regions are 95\% Wilson intervals.}
\label{fig:observability}
\end{figure}

\paragraph{View coverage.} Figure~\ref{fig:observability} compares providing the mask in every camera view with providing it in a selected subset of views. Providing guidance in the wrist views improves performance over side-view-only guidance on Scattered and Cluttered Objects. Wrist-only guidance approaches all-view performance, while Irregular Objects shows no consistent advantage from broader view coverage. These results indicate that the signal in the side view alone does not capture its full benefit, and suggest that the policy relies mostly on the wrist views.

The signal quality results show that the signal does not have to be perfect: a delay of up to 0.5~s lowers the success rate by at most 3 percentage points, and guidance in the wrist views alone approaches all-view performance. Much of the benefit is lost, however, when the signal does not track the scene, as with a static signal or one delayed by several seconds. 

Taken together, the results indicate that, among the factors we study, the signal quality often matters most.

\subsection{Real world experiments}
We evaluate on three real-robot environments described in Section~\ref{section:real-world-envs}: Scattered Objects, Item Sticking Out (ISO), and Chess. All real-world policies use the mask-overlay format selected in simulation, with masks produced online by SAM~3~\citep{carion2025sam3}, and all three environments are evaluated under the blinded, randomised-block protocol: every candidate is evaluated on the same environment instances, in randomised order, with the operator blind to model identity.

\begin{figure}[h]
\centering
\begin{subfigure}[t]{0.49\linewidth}
  \centering
  \includegraphics[width=\linewidth]{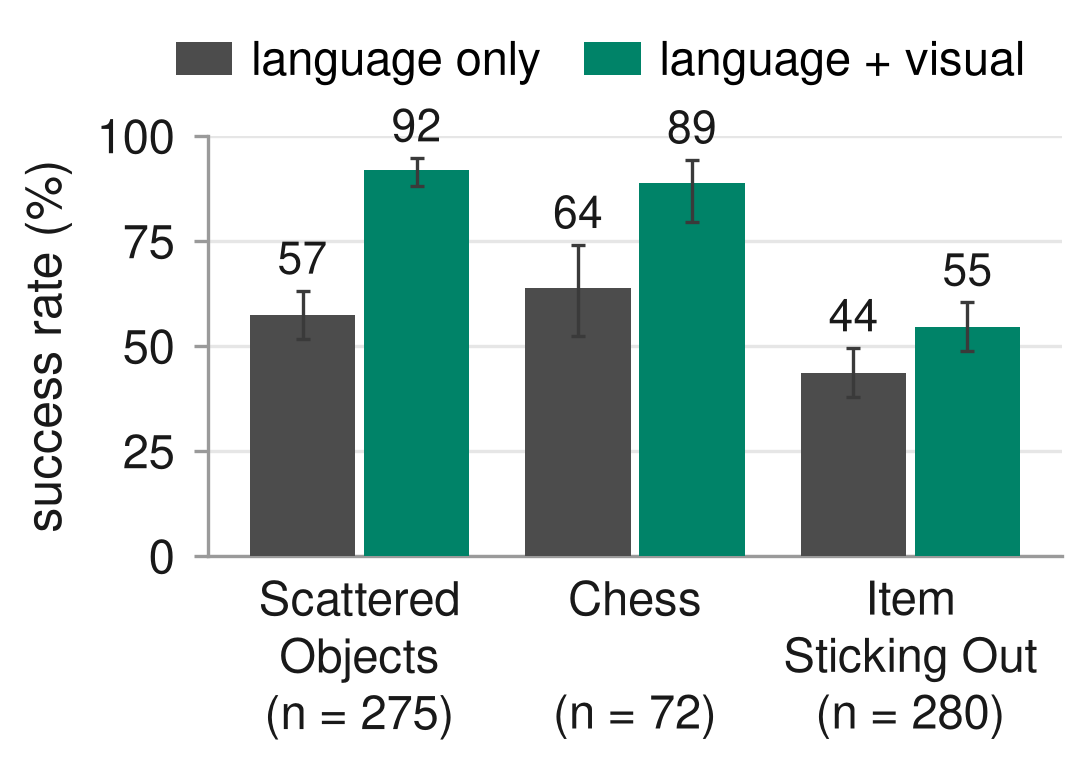}
  \caption{Aggregate results}
  \label{fig:realworld_aggregate}
\end{subfigure}\hfill
\begin{subfigure}[t]{0.49\linewidth}
  \centering
  \includegraphics[width=\linewidth]{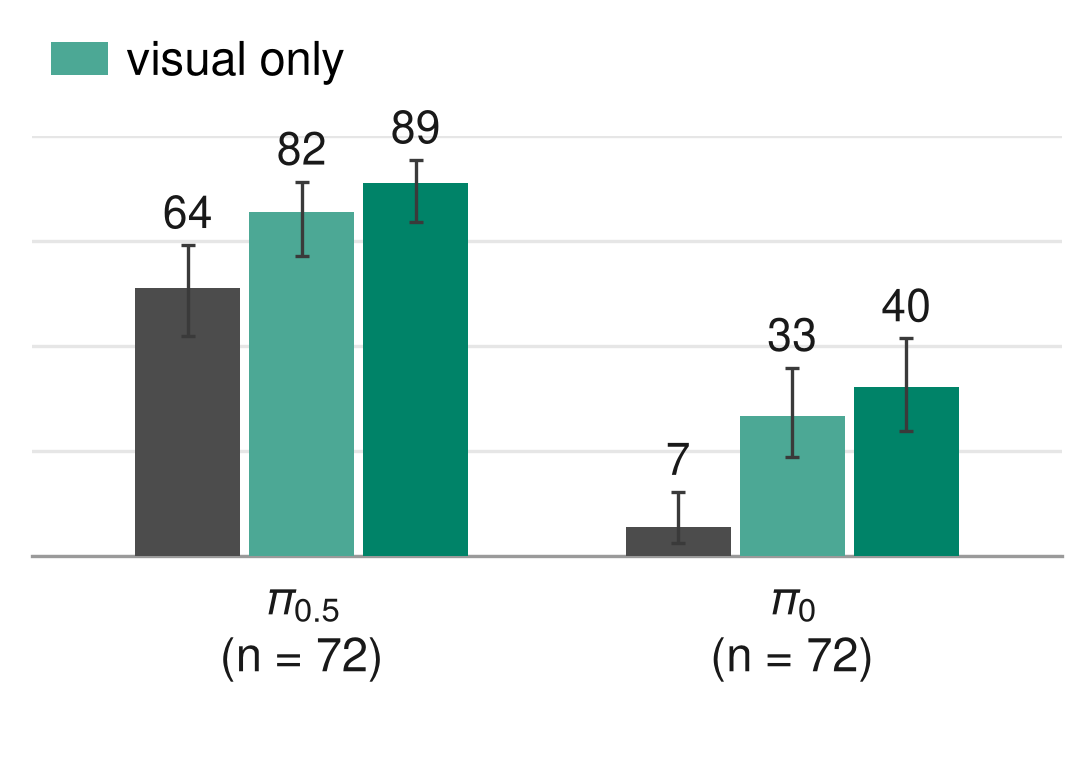}
  \caption{Chess conditioning}
  \label{fig:chess}
\end{subfigure}
\caption{Real-world results. (a) Success rate of $\pi_{0.5}$ with visual guidance and the language-only baseline on the three real-robot tasks; $n$ per model is shown under each task. (b) Chess under three conditions, language only, visual only, and language + visual, for $\pi_{0.5}$ and $\pi_0$.}
\label{fig:realworld-aggregate-and-chess}
\end{figure}

Visual guidance improves performance on all three tasks. Figure~\ref{fig:realworld_aggregate} reports success rate for the policy with visual guidance and the language-only baseline in each environment. Visual guidance outperforms the baseline in every environment, with the largest margin on Scattered Objects and the smallest on ISO. The ordering matches what the task descriptions predict: the gain is largest where the instruction has the most to disambiguate, and smallest on ISO, where the target is identifiable from the scene alone, and the visual signal helps only on the harder-to-perceive instances. We read this as evidence that the benefit of visual instruction scales with how much reference resolution a task demands.

Figure~\ref{fig:chess} shows more detailed results for Chess for both $\pi_{0.5}$ and $\pi_{0}$. Combining the visual signal with language performs best, followed by the visual signal alone, with language alone clearly worst. This ordering holds for both policies. With 72 rollouts per condition, the lead of the combination over the visual signal alone is within the confidence intervals, but the consistent ordering is what we would expect if visual guidance complements language rather than replacing it. We do not see this complementarity in simulation: on Cluttered Objects, a policy trained with an empty or an unrelated instruction performs the same as the policy given both (Appendix~\ref{app:prompt}).

\section{Conclusion}

Visual instructions offer a practical route to more precise VLA control without architectural changes. Our systematic simulation ablations show that their effectiveness depends on both temporal alignment and visual design. Live markers outperform static instructions. Large delays reverse this
advantage, while short delays preserve it, allowing for asynchronous computation of visual signals. Shape effects vary across backbones and tasks, with masks and bounding boxes providing reliable overlay choices among the evaluated configurations. Improvements over language alone on all three real-robot tasks demonstrate the practical value of visual steering. These findings provide an empirical basis for designing future robot interfaces and motivate latency-aware training, adaptive marker updates, and broader evaluation across embodiments and environments. 

Integrating these capabilities with human input or automated perception could enable more responsive and dependable task specification for general-purpose robots.
Our findings could inform interfaces between foundation-model planners and robot policies~\citep{sukhija2026eximo, dipalo2023unified}, motivating automated visual guidance that accounts for both target representation and update latency.

\paragraph{Limitations and Future Work.} For computational reasons, the design-space sweep is conducted on $\pi_{0.5}$, with only a targeted check on other backbones, and the delay and view-coverage experiments use ground-truth masks in simulation. How policies degrade under realistic segmentation errors, and how to train for robustness to them and to outdated signals, is the most direct extension of this work.

\subsection*{Acknowledgements}
We gratefully acknowledge Polish high-performance computing infrastructure PLGrid (HPC Center: ACK Cyfronet AGH) for providing computer facilities and support within computational grant no. PLG/2026/019820.

\subsection*{AI use statement}

In this work, we used generative AI tools to aid or polish writing,
for retrieval and discovery (e.g., finding related work),
for research ideation or execution,
and to draft sections of the paper.
We have not used generative AI tools to generate synthetic datasets or
to prove mathematical claims;
they are not applicable to this work.

We have reviewed all AI-assisted work. We did not rely on LLMs to generate research ideas.
We always verified everything proposed or suggested by an LLM. AI tools were mostly used to speed up
code and figure generation, but everything was always verified by the authors. 
We take responsibility for the final content of this work,
including text, claims or artefacts produced with the aid of generative AI.

\subsection*{Reproducibility statement}
We will release the code and resources required for reproducibility.

\bibliography{iclr2027_conference}
\bibliographystyle{iclr2027_conference}

\newpage

\appendix
\section{Experimental setup}
\label{app:setup}
\begin{table}[h]
\centering
\caption{Robots, demonstrations and evaluation episodes per environment.}
\label{tab:envs}
\small
\begin{tabular}{llccc}
\hline
Environment & Robot & Objects per scene & Demonstrations & Evaluation episodes \\
\hline
\multicolumn{5}{l}{\emph{Simulation}} \\
Scattered Objects & Franka Panda & 5 & 800 & 400 \\
Cluttered Objects & Franka Panda & 10 & 800 & 400 \\
Irregular Objects & Franka Panda & 3 & 800 & 400 \\
\hline
\multicolumn{5}{l}{\emph{Real world}} \\
Scattered Objects & UR10e & $\geq 5$ & 744 & 275 \\
Item Sticking Out & UR10e & $\geq 5$ & 949 & 280 \\
Chess & Trossen WidowX AI & -- & 1500 & 72 \\
\hline
\end{tabular}
\end{table}

We use RTX 5090 GPUs for rollouts and H100, A100, or GH200 for fine-tuning.

\subsection{Simulation}
\label{app:sim}
The policy receives the three camera images, the language instruction, and the end-effector and gripper state, and outputs end-effector poses and gripper commands at 20~Hz. An episode succeeds when the target is in the bin, and no other object is. It fails as soon as another object enters the bin, or after 35 s.

\begin{figure}[h]
\centering
\includegraphics[width=\linewidth]{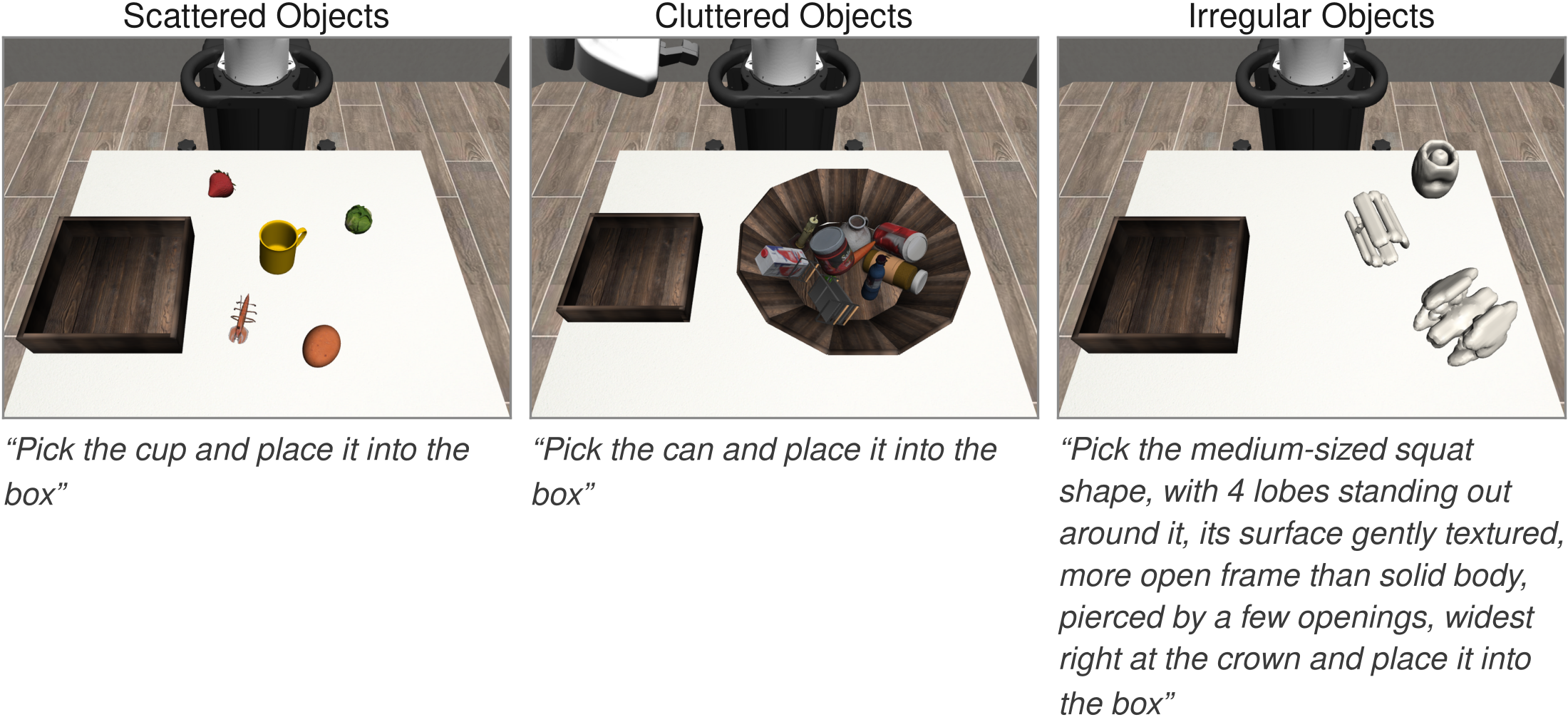}
\caption{Simulated environments at the first frame of one evaluation episode each, with the instruction the policy received.}
\label{fig:sim-envs}
\end{figure}

Figure~\ref{fig:sim-envs} shows one scene from each environment. Scattered and Cluttered Objects use everyday objects from Objaverse, Lightwheel and AI-generated assets. Training uses one object from 40 categories. The evaluation targets are 200 new instances from the training categories and 200 objects from 100 unseen categories. In Irregular Objects, a category is a geometric description of a procedurally generated shape. Instructions follow the template ``Pick the \emph{target} and place it into the box'', e.g., ``Pick the smooth ball clasped by two flat curved arms that arch over it from one side and almost meet, leaving an open gap between each arm and the ball and place it into the box''.

\subsection{Real robot configurations}
\label{app:rrc}
All real robot tasks were executed with our custom controller. During inference, we utilised blending to the nearest position with no real-time chunking~\citep{black2025real} involved. The dataset and controlling frequency were always constant at 50~Hz.

Both Scattered Objects and Item Sticking Out tasks were performed on a UR10e robotic arm with the same end effector and camera configuration.

\subsubsection{Scattered Objects and Item Sticking Out setup}
\begin{figure}[htbp]
    \centering
    \includegraphics[width=0.48\textwidth]{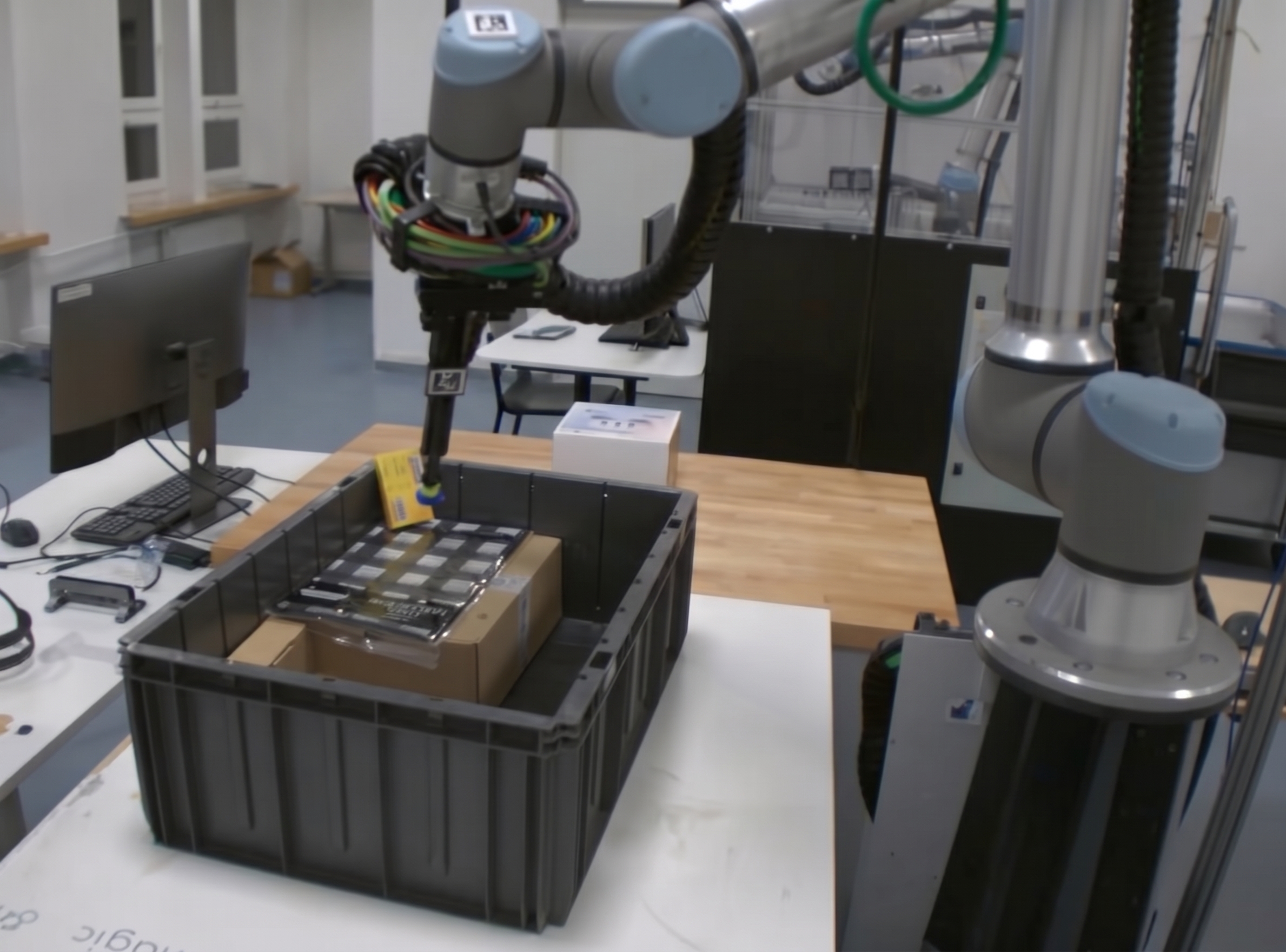}
    \caption{UR10e robotic arm with the suction tool, used for Scattered Objects and Item Sticking Out.}
    \label{fig:iso_setup}
\end{figure}

In this setup, we have our custom suction tool mounted. The setup includes a side camera and two wrist cameras on both sides of the suction tool, near its mount base. This choice is necessary since a single camera has a significant portion of its field of view covered by the tool. A preview of this setup is visible in Figure~\ref{fig:iso_setup}.

\subsubsection{Chess setup}
\label{appendix_robot_configs}
\begin{figure}[htbp]
    \centering
    \begin{subfigure}[b]{0.48\textwidth}
        \centering
        \includegraphics[width=\textwidth]{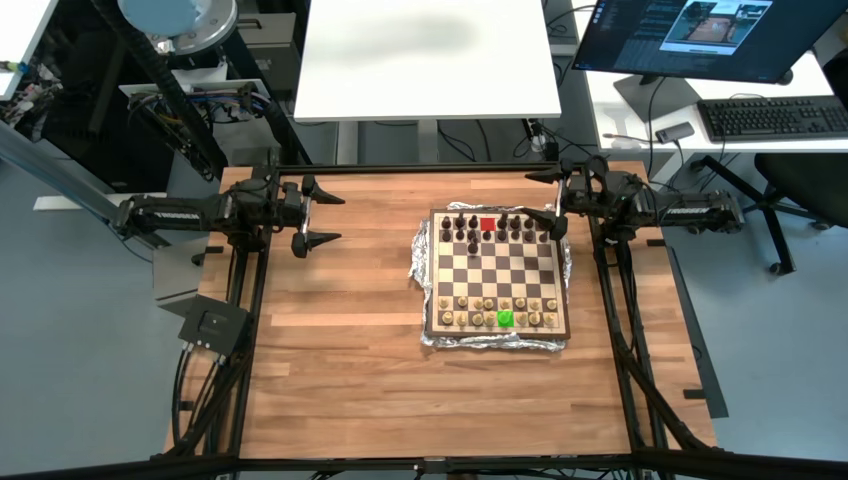}
        \caption{Beginning of an episode}
        \label{fig:chess_start}
    \end{subfigure}
    \hfill
    \begin{subfigure}[b]{0.48\textwidth}
        \centering
        \includegraphics[width=\textwidth]{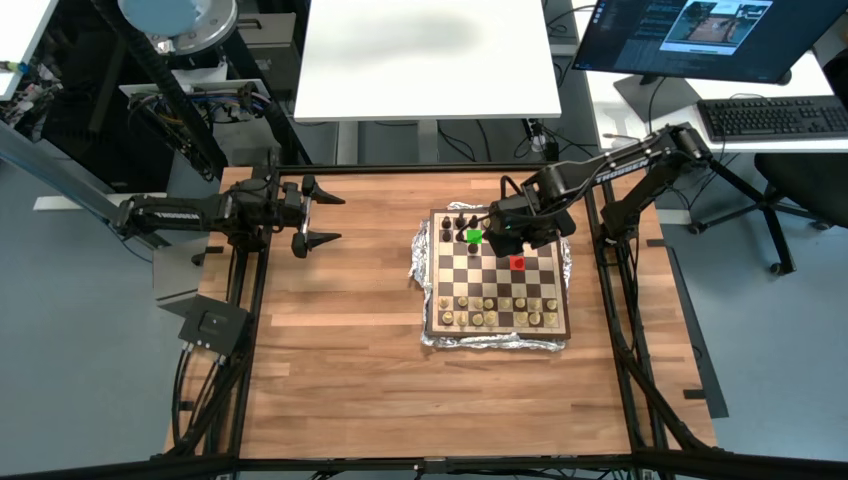}
        \caption{Middle of another episode}
        \label{fig:chess_middle}
    \end{subfigure}
    \caption{Chess setup utilising the Trossen WidowX AI robotic arm, showing visual conditioning masks at different stages of the task. The two images come from different episodes.}
    \label{fig:chess_setup_preview}
\end{figure}

In our chess task, we used a commercially available workstation from TrossenAI (Stationary AI). Both dataset collection and evaluation were performed on the same physical 6-DoF \texttt{Trossen WidowX AI} robotic arm equipped with a parallel gripper. Only a single arm was active during the task. The policy received visual observations from three synchronised camera streams: an overhead (top) view and both in-hand wrist views. In the \textit{visual conditioning} setting, we applied the spatial mask only to the overhead camera stream. Station previews at different trajectory stages are available in Figure~\ref{fig:chess_setup_preview}.

\subsection{Demonstrations and training}
\label{app:training}
In simulation, we collected demonstrations by teleoperation using a VR headset, 20 per training object. We render all visual-signal variants from the same demonstrations using the simulator's ground-truth knowledge.

For each condition, in simulation and on the real robots, we fine-tune the base pretrained policy checkpoint with a batch size of 16 and a single seed. In simulation, policies predict chunks of 30 actions and execute the first 10; on the real robots, they predict chunks of 50 actions and execute the first 20.

\subsection{Evaluation}
\label{app:stats}
All conditions and checkpoints are evaluated on the same scenes. In simulation, we use the same seed, so the starting poses, items present, etc. are identical. 

\subsection{Visual signal rendering}
\label{app:rendering}
\begin{figure}[h]
\centering
\includegraphics[width=0.8\linewidth]{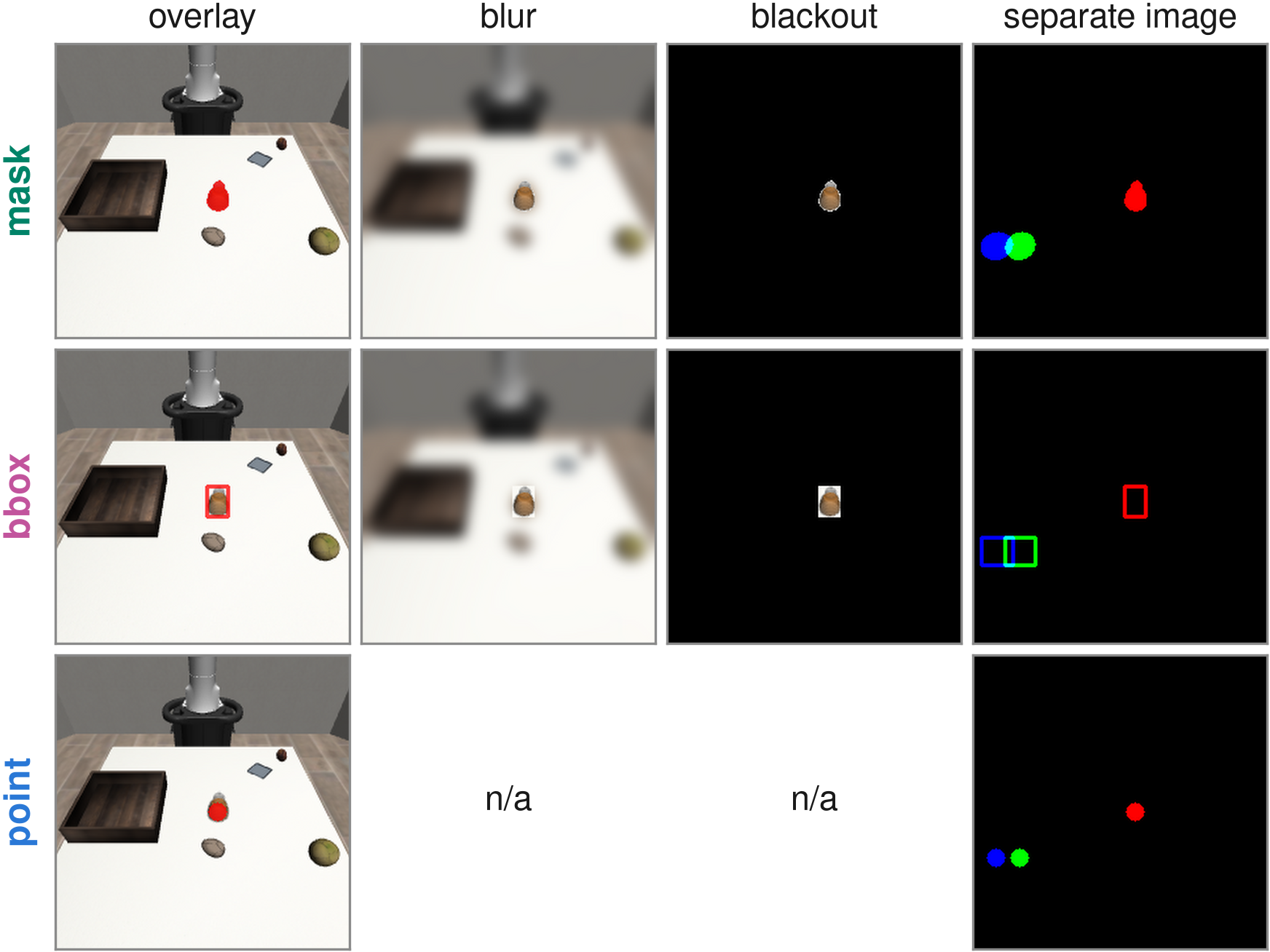}
\caption{Signal shapes and delivery formats. The side-camera view of the same observation for every signal shape (mask, bounding box (bbox), point) and delivery format. For the separate image, we show the additional image input. Point was not tested with blur and blackout.}
\label{fig:inputs-format}
\end{figure}

\begin{figure}[h]
\centering
\includegraphics[width=0.65\linewidth]{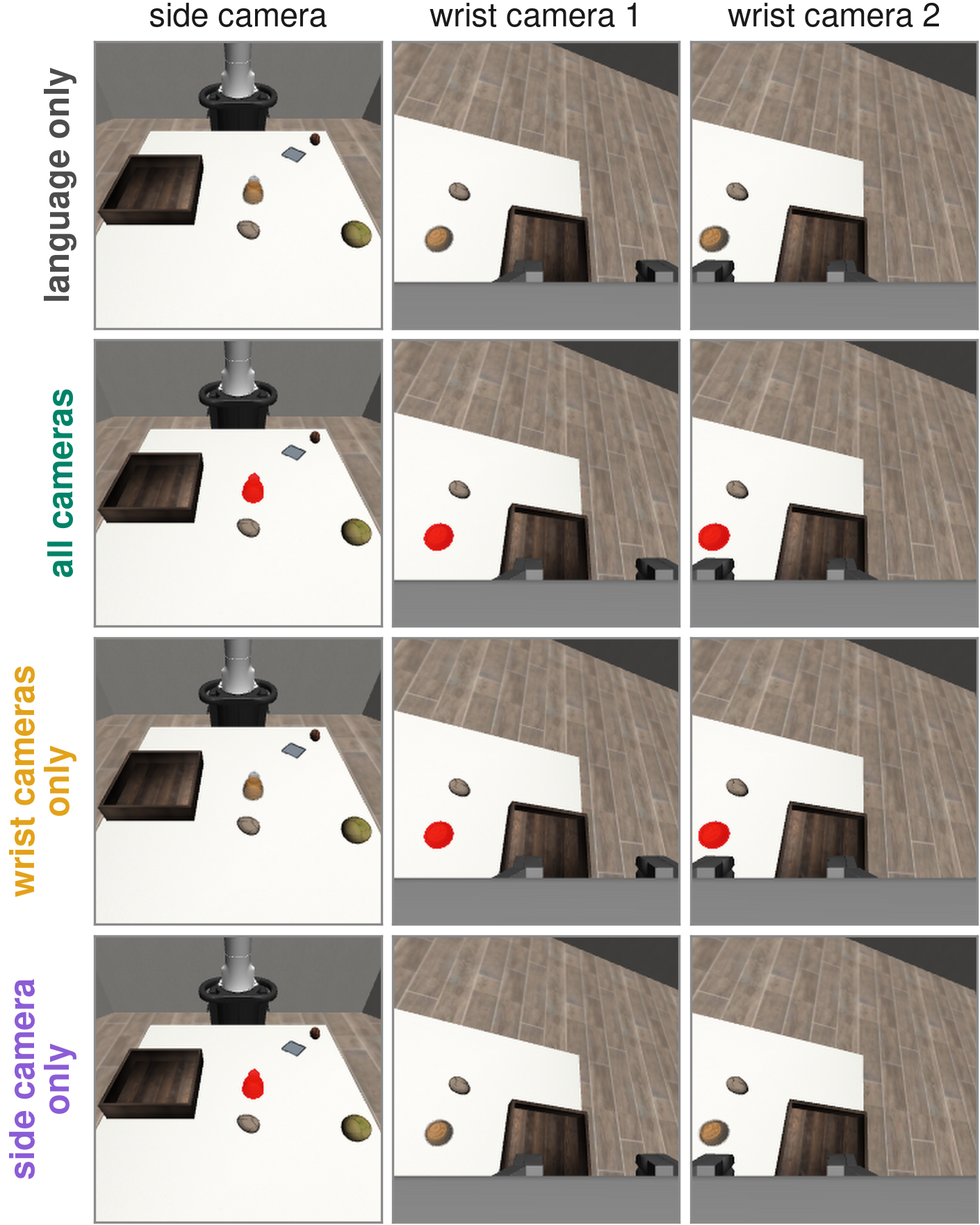}
\caption{View coverage. The three camera views of the same observation when the visual signal is provided in no view, in every view, in the wrist views only, and in the side view only.}
\label{fig:inputs-coverage}
\end{figure}

We draw a bounding box as a 2-pixel outline and a point as a disc of radius 7 pixels. We consider everything outside the chosen shape as background. Overlay paints the shape in red, blackout sets the background to black, and blur applies a Gaussian blur to the background. The separate image adds one image input whose three channels carry signals from the three cameras. Figure~\ref{fig:inputs-format} shows an example observation for every signal shape and delivery format, and Figure~\ref{fig:inputs-coverage} for the view coverage variants.

\FloatBarrier
\section{Additional simulation results}

\subsection{Live and static signals across view coverage}
\label{app:static-side}

\begin{figure}[h]
\centering
\includegraphics[width=0.9\linewidth]{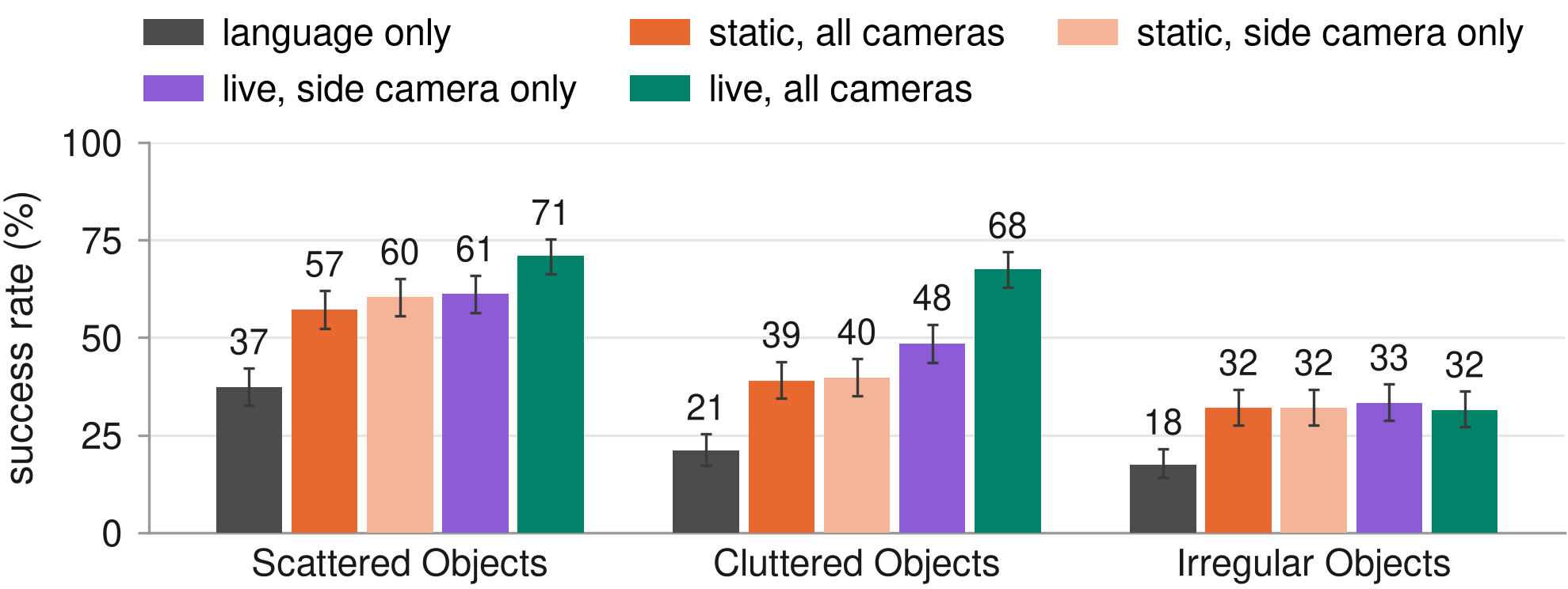}
\caption{Live and static signals across view coverage. Success rate of $\pi_{0.5}$ in the three simulated environments for a static and a live signal, provided in every camera view or in the side view only, compared to the language-only baseline.}
\label{fig:static-side-camera}
\end{figure}

Figure~\ref{fig:static-side-camera} extends the comparison of live and static signals to the case where the signal is provided only in the side view. The live signal is at least as good as the static one. The gap is largest when the signal is provided in every camera view: 14 percentage points on Scattered Objects and 29 on Cluttered Objects. Providing the static signal only in the side view changes its success rate by at most 3 percentage points.

\FloatBarrier
\subsection{Instruction ablation}
\label{app:prompt}

\begin{figure}[h]
\centering
\includegraphics[width=0.7\linewidth]{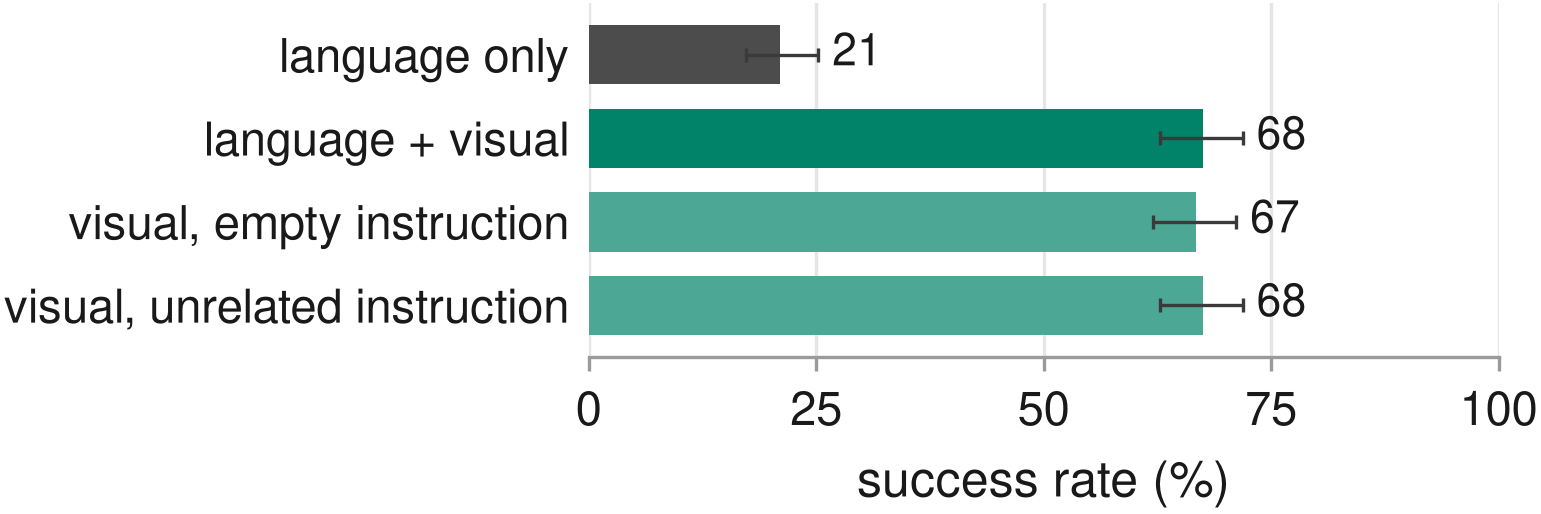}
\caption{Language instruction ablation. Success rate of $\pi_{0.5}$ on Cluttered Objects for the language-only baseline, the policy with both the language instruction and the visual signal, and policies with the visual signal and an empty or unrelated language instruction.}
\label{fig:prompt-ablation}
\end{figure}

We train two additional policies on Cluttered Objects with the mask overlay: one with an empty instruction, and one with an instruction unrelated to the task (``Fold the t-shirt''), used during both training and evaluation. Figure~\ref{fig:prompt-ablation} shows that both perform the same as the policy that receives the correct language instruction.

\FloatBarrier
\subsection{Episode length under signal delay}
\label{app:delay-length}

\begin{figure}[h]
\centering
\includegraphics[width=0.9\linewidth]{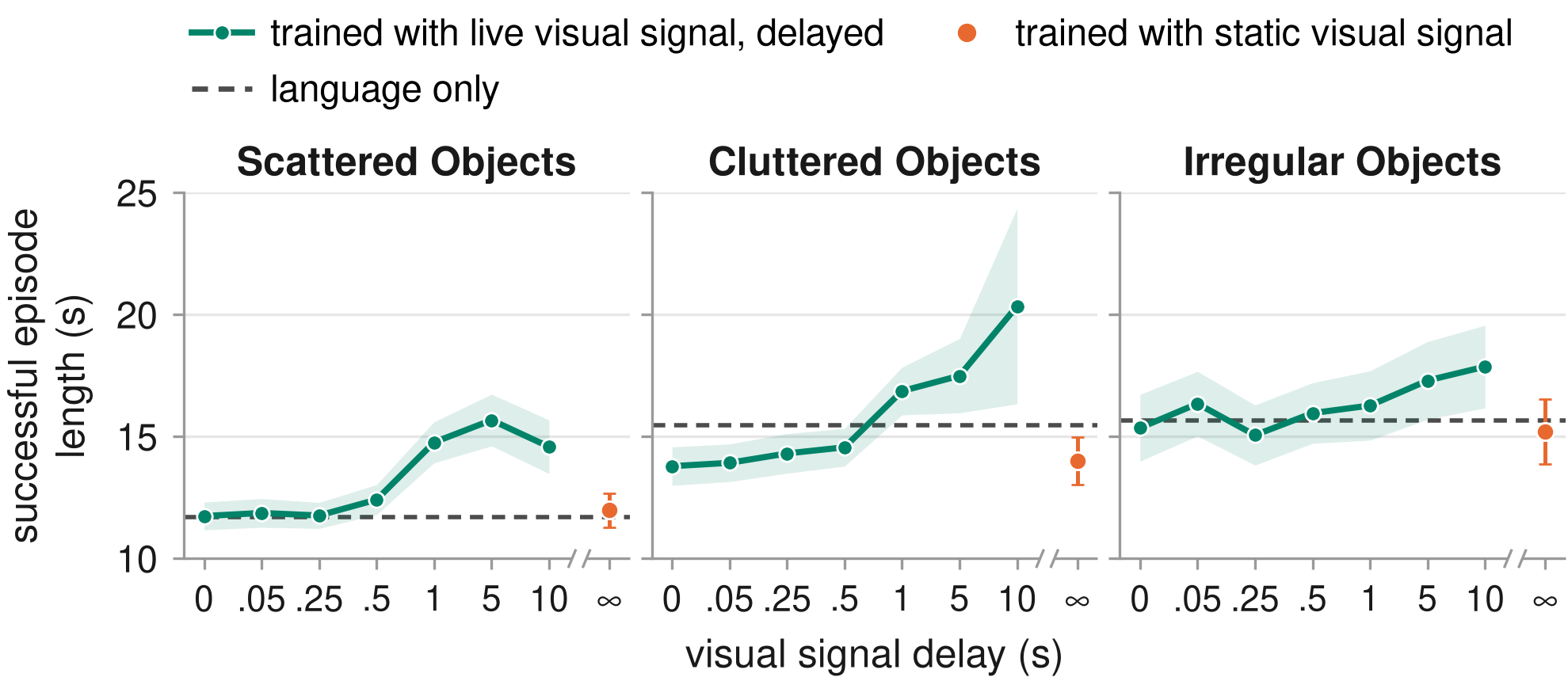}
\caption{Episode length under signal delay. Mean length of successful episodes as a function of the signal delay, in seconds (non-uniform scale), in the three simulated environments, for the same $\pi_{0.5}$ policies as in Figure~\ref{fig:figure-1}.}
\label{fig:delay-length}
\end{figure}

Figure~\ref{fig:delay-length} shows the mean length of successful episodes in the delay sweep of Figure~\ref{fig:figure-1}. In every environment, the policy trained with a live signal takes longer to complete the task when its signal is delayed: in Cluttered Objects at a 10~s delay, its successful episodes take about 50\% longer than without delay. The static policy does not slow down in this way, even though its signal is the most outdated of all: it succeeds just as fast as the live policy does without delay.

\FloatBarrier
\subsection{Signal delay for GR00T}
\label{app:groot}

\begin{figure}[h]
\centering
\includegraphics[width=0.9\linewidth]{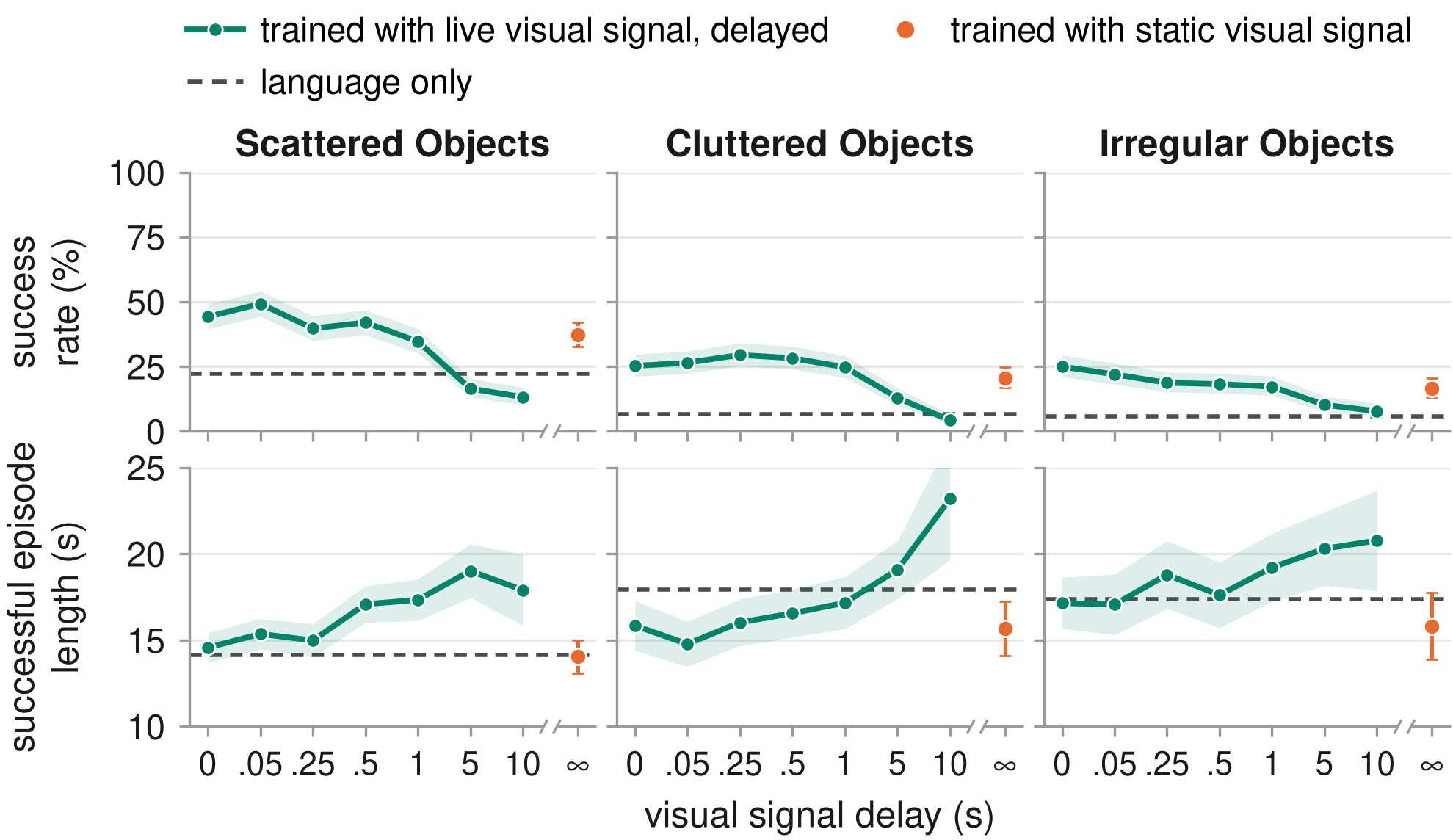}
\caption{Signal delay for GR00T. Success rate (top) and mean length of successful episodes (bottom) as a function of the signal delay, in seconds (non-uniform scale), as in Figures~\ref{fig:figure-1} and~\ref{fig:delay-length}.}
\label{fig:groot-delay}
\end{figure}

We repeat the signal delay sweep for GR00T~N1.7 (Figure~\ref{fig:groot-delay}). As for $\pi_{0.5}$, the policy trained with a live signal degrades and takes longer to complete the task as the delay grows, and at delays of 5~s and more it falls below the policy trained with a static signal in all three environments.

\FloatBarrier
\subsection{Comparison with prior work}
\label{app:prior-work}

We relate the results of the format sweep to three prior works.

\citet{lee2025bring} mark the target for a frozen VLA with a semi-transparent overlay and compare shapes. The gaps are large: in their two benchmark setups, a mask reaches 63\% and 84\% success, a bounding box 34\% and 47\%, and a point 21\% and 32\%. Our policies are fine-tuned with the signal, and with the overlay format their shapes are much closer (Figure~\ref{fig:other-policies}). The best and the worst shape differ by at most 10 percentage points for $\pi_{0.5}$, $\pi_0$, and GR00T, and by at most 16 for SmolVLA.

\citet{tsai2026direct} give the policy a target point in several ways. A point drawn on the image helps much less than their method, which injects the point into the action head. It still improves over their policy without a point: by 2 to 9 percentage points in their simulated generalisation tests, and from 69\% to 89\% success in distribution on their real robot. In our experiments, a drawn point improves over the language-only baseline for every policy in every environment, by 16 to 51 percentage points for $\pi_{0.5}$ and $\pi_0$ and by 9 to 22 for GR00T and SmolVLA. For GR00T and SmolVLA, a mask or a bounding box helps more than a point.

Point-VLA~\citep{yu2025point} fine-tunes $\pi_{0.5}$ and compares a bounding box drawn on the image with an image in which everything outside the box is masked out. The drawn box is better on all four of their tasks. Our results for $\pi_{0.5}$ agree on Scattered and Cluttered Objects, where blackout is worse than overlay for both the mask and the bounding box (Figure~\ref{fig:signal-format}). On Irregular Objects, the two formats perform alike.

\FloatBarrier
\section{Real-robot evaluation}
\label{app:real}

\subsection{Setup}
\label{app:real-setup}

\begin{figure}[h]
\centering
\includegraphics[width=0.7\linewidth]{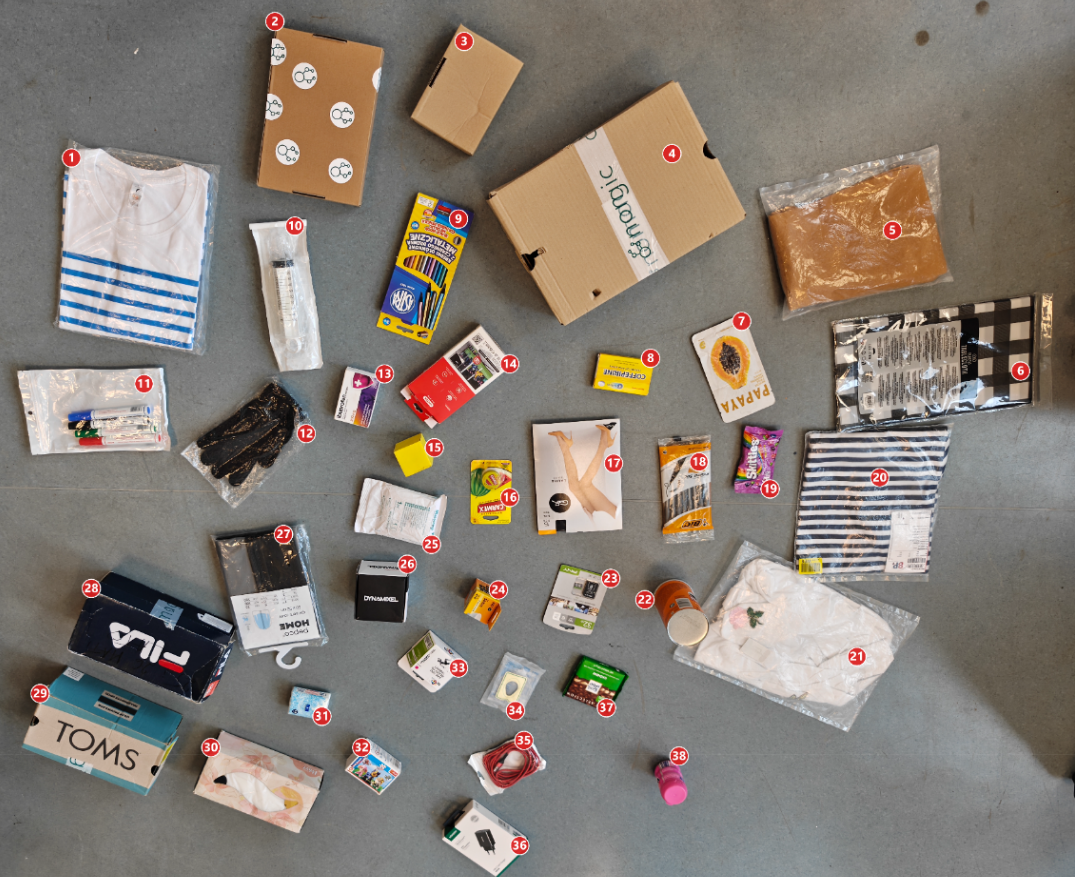}
\caption{Training items of the real-robot Scattered Objects and Item Sticking Out tasks.}
\label{fig:real-train-items}
\end{figure}

\begin{figure}[h]
\centering
\includegraphics[width=0.5\linewidth]{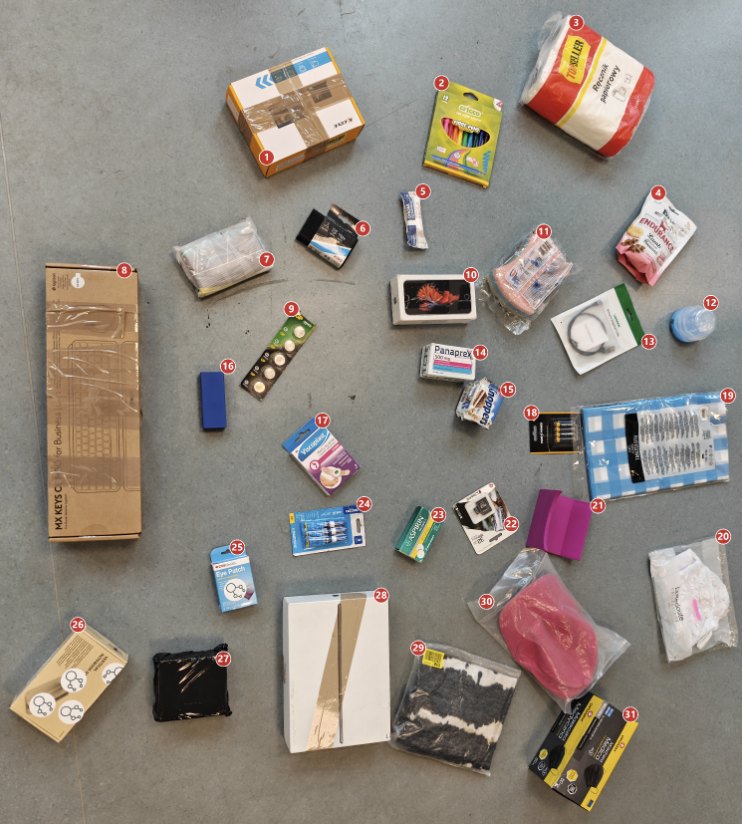}
\caption{Evaluation items of the real-robot Scattered Objects and Item Sticking Out tasks. None of these items appears in the training set (Figure~\ref{fig:real-train-items}).}
\label{fig:real-items}
\end{figure}

Scattered Objects and Item Sticking Out share the same item sets: Figure~\ref{fig:real-train-items} shows the items used to collect training demonstrations, and Figure~\ref{fig:real-items} shows the evaluation items, none of which appear in the training set. We generate masks with SAM~3 and apply no manual correction. In Chess, the source square is highlighted in green and the target square in red.

\FloatBarrier
\subsection{Blinding and resets}
Visual guidance is initialised once per instance, before any model in the round runs, and the guidance pipeline runs identically regardless of whether the current model uses masks or not. Rollout inference latency is equal across models. The person supervising the evaluation session therefore does not know whether the current rollout uses visual signal conditioning.

Between rollouts on the same scene, we restore item placements. In the real world, some aspects, such as poses of items the robot interacted with and ambient lighting, cannot be controlled exactly. These residual differences are shared across models in expectation due to order randomisation.

\FloatBarrier
\subsection{Termination and failure criteria}
A rollout is terminated and counts as a failure after a limit of inferences is reached or upon a protective stop of the robot. The budget is 110 policy inferences for Scattered Objects and Item Sticking Out. For Scattered Objects, we also terminate the episode if an incorrect object is placed in the bin, matching the termination criteria of the respective simulation environment. For chess, we similarly end the episode if an incorrect piece is grabbed, the target piece is placed on an incorrect square, or the policy destroys the board state in any way.

\end{document}

%% file: math_commands.tex
\usepackage{amsmath,amsfonts,bm}

\def\eqref#1{equation~\ref{#1}}

\def\1{\bm{1}}

\DeclareMathAlphabet{\mathsfit}{\encodingdefault}{\sfdefault}{m}{sl}
\SetMathAlphabet{\mathsfit}{bold}{\encodingdefault}{\sfdefault}{bx}{n}



%% file: iclr2027_conference.bib
@article{sukhija2026eximo,
  title   = {{EXIMO}: {VLM} Guided Exploration of {VLA} Policies},
  author  = {Sukhija, Bhavya and Groth, Oliver and Shridhar, Mohit and
             Hertweck, Tim and Bloesch, Michael and Wulfmeier, Markus and
             Abdolmaleki, Abbas and Riedmiller, Martin},
  journal = {arXiv preprint arXiv:2608.19891},
  year    = {2026},
  url     = {https://arxiv.org/abs/2608.19891}
}

@article{dipalo2023unified,
  title   = {Towards a Unified Agent with Foundation Models},
  author  = {Di Palo, Norman and Byravan, Arunkumar and
             Hasenclever, Leonard and Wulfmeier, Markus and
             Heess, Nicolas and Riedmiller, Martin},
  journal = {arXiv preprint arXiv:2307.09668},
  year    = {2023},
  url     = {https://arxiv.org/abs/2307.09668}
}

@misc{huang2025robogroundroboticmanipulationgrounded,
  title={RoboGround: Robotic Manipulation with Grounded Vision-Language Priors},
  author={Haifeng Huang and Xinyi Chen and Yilun Chen and Hao Li and Xiaoshen Han and Zehan Wang and Tai Wang and Jiangmiao Pang and Zhou Zhao},
  year={2025},
  eprint={2504.21530},
  archivePrefix={arXiv},
  primaryClass={cs.RO},
  url={https://arxiv.org/abs/2504.21530}
}

@misc{hancock2024runtimeobservationinterventionsmake,
  title={Run-time Observation Interventions Make Vision-Language-Action Models More Visually Robust},
  author={Asher J. Hancock and Allen Z. Ren and Anirudha Majumdar},
  year={2024},
  eprint={2410.01971},
  archivePrefix={arXiv},
  primaryClass={cs.RO},
  url={https://arxiv.org/abs/2410.01971}
}

@misc{vo2026clutterrobustvisionlanguageactionmodelsobjectcentric,
  title={Clutter-Robust Vision-Language-Action Models through Object-Centric and Geometry Grounding},
  author={Khoa Vo and Taisei Hanyu and Yuki Ikebe and Trong Thang Pham and Nhat Chung and Minh Nhat Vu and Duy Nguyen Ho Minh and Anh Nguyen and Anthony Gunderman and Chase Rainwater and Ngan Le},
  year={2026},
  eprint={2512.22519},
  archivePrefix={arXiv},
  primaryClass={cs.RO},
  url={https://arxiv.org/abs/2512.22519}
}

@misc{yu2026maskwamunifyingmaskprompting,
  title={MaskWAM: Unifying Mask Prompting and Prediction for World-Action Models},
  author={Hanyang Yu and Haitao Lin and Jingbo Zhang and Wenyao Zhang and Chenghao Gu and Heng Li and Ping Tan},
  year={2026},
  eprint={2606.13515},
  archivePrefix={arXiv},
  primaryClass={cs.CV},
  url={https://arxiv.org/abs/2606.13515}
}

@inproceedings{stone2023moo,
  title        = {Open-World Object Manipulation using Pre-Trained Vision-Language Models},
  author       = {Stone, Austin and Xiao, Ted and Lu, Yao and Gopalakrishnan, Keerthana and Lee, Kuang-Huei and Vuong, Quan and Wohlhart, Paul and Kirmani, Sean and Zitkovich, Brianna and Xia, Fei and Finn, Chelsea and Hausman, Karol},
  booktitle    = {Conference on Robot Learning (CoRL)},
  year         = {2023},
  eprint       = {2303.00905},
  archivePrefix= {arXiv},
  primaryClass = {cs.RO},
  url          = {https://arxiv.org/abs/2303.00905}
}

@misc{yang2023setofmark,
  title        = {Set-of-Mark Prompting Unleashes Extraordinary Visual Grounding in {GPT-4V}},
  author       = {Yang, Jianwei and Zhang, Hao and Li, Feng and Zou, Xueyan and Li, Chunyuan and Gao, Jianfeng},
  year         = {2023},
  eprint       = {2310.11441},
  archivePrefix= {arXiv},
  primaryClass = {cs.CV},
  url          = {https://arxiv.org/abs/2310.11441}
}

@misc{fan2025interleavevla,
  title        = {Interleave-VLA: Enhancing Robot Manipulation with Interleaved Image-Text Instructions},
  author       = {Fan, Cunxin and Jia, Xiaosong and Sun, Yihang and Wang, Yixiao and Wei, Jianglan and Gong, Ziyang and Zhao, Xiangyu and Tomizuka, Masayoshi and Yang, Xue and Yan, Junchi and Ding, Mingyu},
  year         = {2025},
  eprint       = {2505.02152},
  archivePrefix= {arXiv},
  primaryClass = {cs.RO},
  url          = {https://arxiv.org/abs/2505.02152}
}

@misc{liang2026pixelvla,
  title        = {PixelVLA: Advancing Pixel-level Understanding in Vision-Language-Action Model},
  author       = {Liang, Wenqi and Sun, Gan and He, Yao and Dong, Jiahua and Dai, Suyan and Laptev, Ivan and Khan, Salman and Cong, Yang},
  year         = {2026},
  eprint       = {2511.01571},
  archivePrefix= {arXiv},
  primaryClass = {cs.CV},
  url          = {https://arxiv.org/abs/2511.01571}
}

@misc{gu2023rttrajectory,
  title        = {RT-Trajectory: Robotic Task Generalization via Hindsight Trajectory Sketches},
  author       = {Gu, Jiayuan and Kirmani, Sean and Wohlhart, Paul and Lu, Yao and Gonzalez Arenas, Montserrat and Rao, Kanishka and Yu, Wenhao and Fu, Chuyuan and Gopalakrishnan, Keerthana and Xu, Zhuo and Sundaresan, Priya and Xu, Peng and Su, Hao and Hausman, Karol and Finn, Chelsea and Vuong, Quan and Xiao, Ted},
  year         = {2023},
  eprint       = {2311.01977},
  archivePrefix= {arXiv},
  primaryClass = {cs.RO},
  url          = {https://arxiv.org/abs/2311.01977}
}

@inproceedings{myers2023grif,
  title        = {Goal Representations for Instruction Following: A Semi-Supervised Language Interface to Control},
  author       = {Myers, Vivek and He, Andre and Fang, Kuan and Walke, Homer and Hansen-Estruch, Philippe and Cheng, Ching-An and Jalobeanu, Mihai and Kolobov, Andrey and Dragan, Anca and Levine, Sergey},
  booktitle    = {Conference on Robot Learning (CoRL)},
  year         = {2023},
  eprint       = {2307.00117},
  archivePrefix= {arXiv},
  primaryClass = {cs.RO},
  url          = {https://arxiv.org/abs/2307.00117}
}

@misc{octo2024,
  title        = {Octo: An Open-Source Generalist Robot Policy},
  author       = {{Octo Model Team} and Ghosh, Dibya and Walke, Homer and Pertsch, Karl and Black, Kevin and Mees, Oier and Dasari, Sudeep and Hejna, Joey and Kreiman, Tobias and Xu, Charles and Luo, Jianlan and Tan, You Liang and Chen, Lawrence Yunliang and Sanketi, Pannag and Vuong, Quan and Xiao, Ted and Sadigh, Dorsa and Finn, Chelsea and Levine, Sergey},
  year         = {2024},
  eprint       = {2405.12213},
  archivePrefix= {arXiv},
  primaryClass = {cs.RO},
  url          = {https://arxiv.org/abs/2405.12213}
}

@misc{lee2025molmoact,
  title        = {MolmoAct: Action Reasoning Models that can Reason in Space},
  author       = {Lee, Jason and Duan, Jiafei and Fang, Haoquan and Deng, Yuquan and Liu, Shuo and Li, Boyang and Fang, Bohan and Zhang, Jieyu and Wang, Yi Ru and Lee, Sangho and Han, Winson and Pumacay, Wilbert and Wu, Angelica and Hendrix, Rose and Farley, Karen and VanderBilt, Eli and Farhadi, Ali and Fox, Dieter and Krishna, Ranjay},
  year         = {2025},
  eprint       = {2508.07917},
  archivePrefix= {arXiv},
  primaryClass = {cs.RO},
  url          = {https://arxiv.org/abs/2508.07917}
}

@inproceedings{fang2024moka,
  title        = {MOKA: Open-World Robotic Manipulation through Mark-Based Visual Prompting},
  author       = {Liu, Fangchen and Fang, Kuan and Abbeel, Pieter and Levine, Sergey},
  booktitle    = {Robotics: Science and Systems (RSS)},
  year         = {2024},
  eprint       = {2403.03174},
  archivePrefix= {arXiv},
  primaryClass = {cs.RO},
  url          = {https://arxiv.org/abs/2403.03174}
}

@misc{li2025crayonrobo,
  title        = {CrayonRobo: Object-Centric Prompt-Driven Vision-Language-Action Model for Robotic Manipulation},
  author       = {Li, Xiaoqi and Xu, Lingyun and Zhang, Mingxu and Liu, Jiaming and Shen, Yan and Ponomarenko, Iaroslav and Xu, Jiahui and Heng, Liang and Huang, Siyuan and Zhang, Shanghang and Dong, Hao},
  year         = {2025},
  eprint       = {2505.02166},
  archivePrefix= {arXiv},
  primaryClass = {cs.RO},
  url          = {https://arxiv.org/abs/2505.02166}
}

@article{brohan2023rt2,
  title={RT-2: Vision-Language-Action Models Transfer Web Knowledge to Robotic Control},
  author={Brohan, Anthony and Brown, Noah and Carbajal, Justice and Chebotar, Yevgen and Chen, Xi and Choromanski, Krzysztof and Ding, Tianli and Driess, Danny and Dubey, Avinava and Finn, Chelsea and others},
  journal={arXiv preprint arXiv:2307.15818},
  year={2023}
}

@article{kim2024openvla,
  title={OpenVLA: An Open-Source Vision-Language-Action Model},
  author={Kim, Moo Jin and Pertsch, Karl and Karamcheti, Siddharth and Xiao, Ted and Balakrishna, Ashwin and Nair, Suraj and Rafailov, Rafael and Foster, Ethan and Lam, Grace and Sanketi, Pannag and others},
  journal={arXiv preprint arXiv:2406.09246},
  year={2024}
}

@article{black2024pi0,
  title={$\pi_0$: A Vision-Language-Action Flow Model for General Robot Control},
  author={Black, Kevin and Brown, Noah and Driess, Danny and Esmail, Adnan and Equi, Michael and Finn, Chelsea and Fusai, Niccolo and Groom, Lachy and Hausman, Karol and Ichter, Brian and others},
  journal={arXiv preprint arXiv:2410.24164},
  year={2024}
}

@article{intelligence2025pi05,
  title={$\pi_{0.5}$: a Vision-Language-Action Model with Open-World Generalization},
  author={{Physical Intelligence} and Black, Kevin and Brown, Noah and Darpinian, James and Dhabalia, Karan and Driess, Danny and Esmail, Adnan and Equi, Michael and Finn, Chelsea and Fusai, Niccolo and others},
  journal={arXiv preprint arXiv:2504.16054},
  year={2025}
}

@article{liberoplus2025,
  title={{LIBERO-Plus}: In-depth Robustness Analysis of Vision-Language-Action Models},
  author={Fei, Senyu and Wang, Siyin and Shi, Junhao and Dai, Zihao and Cai, Jikun and Qian, Pengfang and Ji, Li and He, Xinzhe and Zhang, Shiduo and Fei, Zhaoye and Fu, Jinlan and Gong, Jingjing and Qiu, Xipeng},
  journal={arXiv preprint arXiv:2510.13626},
  year={2025}
}

@article{liberocf2026,
  title={When Vision Overrides Language: Evaluating and Mitigating Counterfactual Failures in {VLAs}},
  author={Fang, Yu and Feng, Yuchun and Jing, Dong and Liu, Jiaqi and Yang, Yue and Wei, Zhenyu and Szafir, Daniel and Ding, Mingyu},
  journal={arXiv preprint arXiv:2602.17659},
  year={2026}
}

@article{breakinglockin2026,
  title={Breaking Lock-In: Preserving Steerability under Low-Data {VLA} Post-Training},
  author={Huang, Suning and Shao, Jiaqi and Wang, Ke and Chen, Qianzhong and Sun, Jiankai and Guo, Yanjiang and Schwager, Mac and Bohg, Jeannette},
  journal={arXiv preprint arXiv:2604.23121},
  year={2026}
}

@article{resteer2026,
  title={{ReSteer}: Quantifying and Refining the Steerability of Multitask Robot Policies},
  author={Chen, Zhenyang and Tian, Alan and Wang, Liquan and Joffe, Benjamin and Lin, Yingyan Celine and Chen, Yuxiao and Karamcheti, Siddharth and Xu, Danfei},
  journal={arXiv preprint arXiv:2603.17300},
  year={2026}
}

@article{shukor2025smolvla,
  title={{SmolVLA}: A Vision-Language-Action Model for Affordable and Efficient Robotics},
  author={Shukor, Mustafa and Aubakirova, Dana and Capuano, Francesco and Kooijmans, Pepijn and Palma, Steven and Zouitine, Adil and Aractingi, Michel and Pascal, Caroline and Russi, Martino and Marafioti, Andres and others},
  journal={arXiv preprint arXiv:2506.01844},
  year={2025}
}

@article{geminirobotics2025,
  title={Gemini Robotics 1.5: Pushing the Frontier of Generalist Robots with Advanced Embodied Reasoning, Thinking, and Motion Transfer},
  author={{Gemini Robotics Team} and others},
  journal={Google DeepMind technical report},
  year={2025}
}

@misc{nvidia2026groot17,
  title={{NVIDIA Isaac GR00T N1.7}},
  author={{NVIDIA}},
  year={2026},
  howpublished={\url{https://huggingface.co/nvidia/GR00T-N1.7-3B}},
  note={Model release; architecture described in \citet{nvidia2025groot}}
}

@article{nvidia2025groot,
  title={{GR00T N1}: An Open Foundation Model for Generalist Humanoid Robots},
  author={{NVIDIA} and Bjorck, Johan and Casta{\~n}eda, Fernando and Cherniadev, Nikita and Da, Xingye and Ding, Runyu and Fan, Linxi and Fang, Yu and Fox, Dieter and Hu, Fengyuan and others},
  journal={arXiv preprint arXiv:2503.14734},
  year={2025}
}

@inproceedings{li2025controlvla,
  title={{ControlVLA}: Few-shot Object-centric Adaptation for Pre-trained Vision-Language-Action Models},
  author={Li, Puhao and Wu, Yingying and Xi, Ziheng and Li, Wanlin and Huang, Yuzhe and Zhang, Zhiyuan and Chen, Yinghan and Wang, Jianan and Zhu, Song-Chun and Liu, Tengyu and others},
  booktitle={Conference on Robot Learning (CoRL)},
  year={2025},
  note={arXiv:2506.16211}
}

@article{wang2026vpvla,
  title={{VP-VLA}: Visual Prompting as an Interface for Vision-Language-Action Models},
  author={Wang, Zixuan and Chen, Yuxin and Liu, Yuqi and Ye, Jinhui and Chen, Pengguang and Lu, Changsheng and Liu, Shu and Yu, Bei and Jia, Jiaya},
  journal={arXiv preprint arXiv:2603.22003},
  year={2026}
}

@article{carion2025sam3,
  title={{SAM 3}: Segment Anything with Concepts},
  author={Carion, Nicolas and Gustafson, Laura and Hu, Yuan-Ting and Debnath, Shoubhik and Hu, Ronghang and Suris, Didac and Ryali, Chaitanya and Alwala, Kalyan Vasudev and Khedr, Haitham and Huang, Andrew and Lei, Jie and Ma, Tengyu and Guo, Baishan and Kalla, Arpit and Marks, Markus and Greer, Joseph and Wang, Meng and Sun, Peize and R{\"a}dle, Roman and Afouras, Triantafyllos and Mavroudi, Effrosyni and Xu, Katherine and Wu, Tsung-Han and Zhou, Yu and Momeni, Liliane and Hazra, Rishi and Ding, Shuangrui and Vaze, Sagar and Porcher, Francois and Li, Feng and Li, Siyuan and Kamath, Aishwarya and Cheng, Ho Kei and Doll{\'a}r, Piotr and Ravi, Nikhila and Saenko, Kate and Zhang, Pengchuan and Feichtenhofer, Christoph},
  journal={arXiv preprint arXiv:2511.16719},
  year={2025}
}

@article{yu2025point,
  title={{Point What You Mean}: Visually Grounded Instruction Policy},
  author={Yu, Hang and Zhao, Juntu and Liu, Yufeng and Li, Kaiyu and Ma, Cheng and Zhang, Di and Hu, Yingdong and Chen, Guang and Xie, Junyuan and Guo, Junliang and Zhao, Junqiao and Gao, Yang},
  journal={arXiv preprint arXiv:2512.18933},
  year={2025}
}

@article{zhang2025peek,
  title={{PEEK}: Guiding and Minimal Image Representations for Zero-Shot Generalization of Robot Manipulation Policies},
  author={Zhang, Jesse and Memmel, Marius and Kim, Kevin and Fox, Dieter and Thomason, Jesse and Ramos, Fabio and B{\i}y{\i}k, Erdem and Gupta, Abhishek and Li, Anqi},
  journal={arXiv preprint arXiv:2509.18282},
  year={2025}
}

@article{wu2026choose,
  title={Choose What to Manipulate: Revealing Data Scaling Laws in Bounding-Box Guided Policies for Semantic Manipulation},
  author={Wu, Yihao and Ma, Jinming and Tan, Junbo and Yu, Yanzhao and Li, Shoujie and Zhou, Mingliang and Xiang, Diyun and Wang, Xueqian},
  journal={arXiv preprint arXiv:2602.11885},
  year={2026}
}

@article{wu2025sam2grasp,
  title={{SAM2Grasp}: Resolve Multi-modal Grasping via Prompt-conditioned Temporal Action Prediction},
  author={Wu, Shengkai and Yang, Jinrong and Luo, Wenqiu and Gao, Linfeng and Shang, Chaohui and Zhi, Meiyu and Sun, Mingshan and Yang, Fangping and Ren, Liangliang and Zhao, Yong},
  journal={arXiv preprint arXiv:2512.02609},
  year={2025}
}

@article{black2025real,
  title={Real-Time Execution of Action Chunking Flow Policies},
  author={Black, Kevin and Galliker, Manuel Y. and Levine, Sergey},
  journal={arXiv preprint arXiv:2506.07339},
  year={2025}
}

@article{lee2025bring,
  title={Bring My Cup! Personalizing Vision-Language-Action Models with Visual Attentive Prompting},
  author={Lee, Sangoh and Mo, Sangwoo and Han, Wook-Shin},
  journal={arXiv preprint arXiv:2512.20014},
  year={2025}
}

@article{tsai2026direct,
  title={Direct Action-Head Injection of A Grounded {3D} Point Unlocks Spatial and Task Generalization},
  author={Tsai, Shiang-Feng and Jhang, Jin-Cheng and Tai, Yen-Ling and Lai, Jia-Hong and Wong, Shih-Yun and Hsu, Kang-Tung and Chen, Yi-Ting and Sun, Min},
  journal={arXiv preprint arXiv:2606.27663},
  year={2026}
}

@article{wu2026topology,
  title={Topology-Informed Visual Prompting For Vision Language Action Policies},
  author={Wu, Haoyang and Kumar, Abhinav and Berenson, Dmitry},
  journal={arXiv preprint arXiv:2609.23944},
  year={2026}
}
